\documentclass[10pt,twocolumn,letterpaper]{article}

\usepackage[pagenumbers]{wacv} %

\long\def\revise#1{#1}   %

\newcommand{\ourmodel}{CamPrompt\xspace}
\newcommand{\recammaster}{ReCamMaster\xspace}
\newcommand{\gcdolly}{GCD\xspace}
\newcommand{\das}{DaS\xspace}
\newcommand{\textonlyzeroshot}{Zero-shot\xspace}

\usepackage{amsmath,amsfonts,bm}
\usepackage{booktabs}
\usepackage{gensymb}

\definecolor{wacvblue}{rgb}{0.21,0.49,0.74}
\usepackage[breaklinks,colorlinks,allcolors=wacvblue,hypertexnames=false]{hyperref}
\usepackage[accsupp]{axessibility}

\def\wacvPaperID{456} %
\def\confName{WACV}
\def\confYear{2027}

\title{\ourmodel: Camera-Controlled Video-to-Video Generation from Text Prompt}

\author{%
Xinhao Liu \hspace{0.9em}Kan Chen$^{*}$ \hspace{0.9em}Yuan Zhong \hspace{0.9em}Pengchong Jin$^{\dagger}$ \hspace{0.9em}Yan Xu \hspace{0.9em}Zhuoyuan Chen$^{\ddagger}$ \hspace{0.9em}Ting Yu\\
Google
}

\begin{document}
\twocolumn[{%
\renewcommand\twocolumn[1][]{#1}%
\maketitle
\vspace{-30pt}
\begin{center}
    \includegraphics[width=\textwidth]{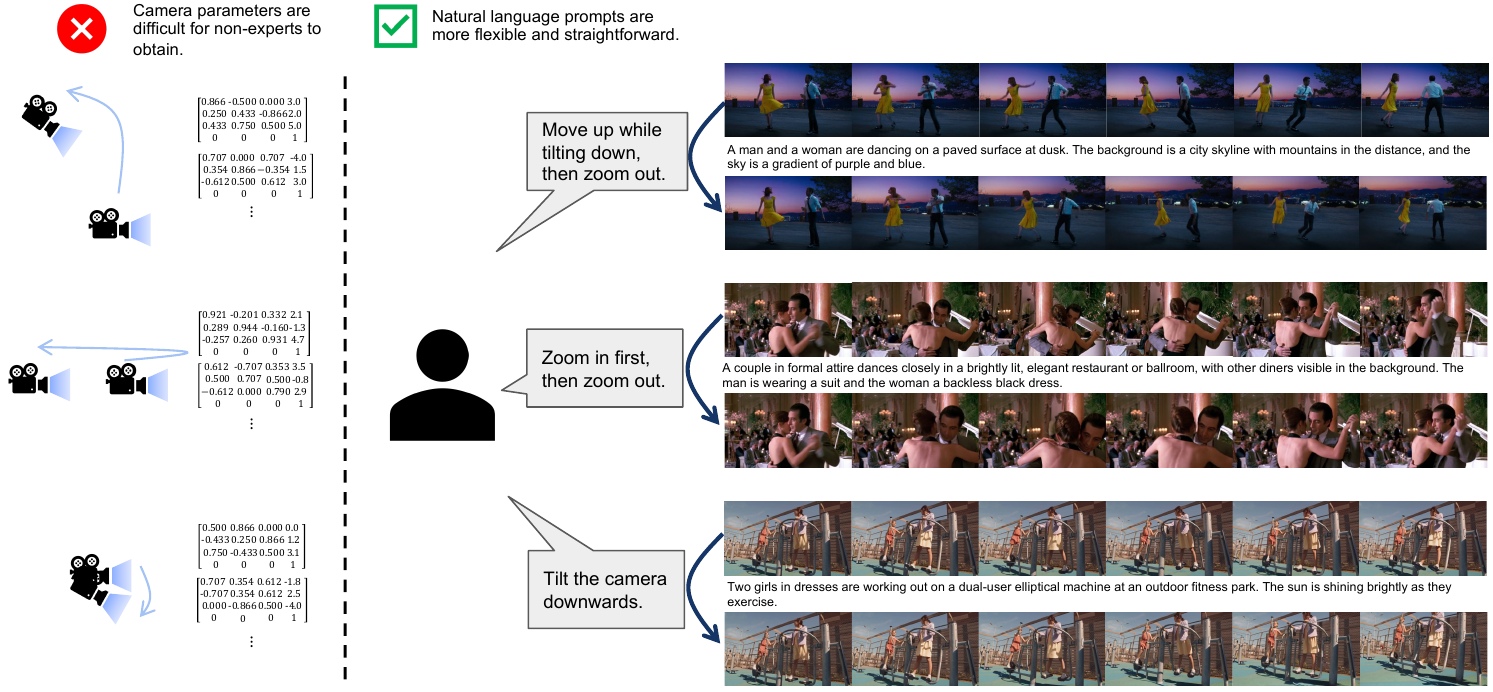} 
    \vspace{-0.5cm}
    \captionof{figure}{\textbf{Overview of \ourmodel.} Given a source video, its caption, and a simple user-provided text instruction of camera movement, \ourmodel re-shoots the source video at a new camera trajectory described by the text instruction. There is no need for complex control formats such as camera parameters or flow maps.}
    \label{fig:overview}
\end{center}
}]
\begingroup
\renewcommand{\thefootnote}{\fnsymbol{footnote}}
\footnotetext[1]{Work done while at Google. Current Affiliation: SpaceXSI}
\footnotetext[2]{Work done while at Google. Current Affiliation: Apple}
\footnotetext[3]{Work done while at Google. Current Affiliation: Microsoft}
\endgroup
\begin{abstract}
Controlling camera motion is essential for video generation, as it offers creators a powerful cinematic tool for shaping visual narratives. However, existing camera-controlled video generation models rely on complex and opaque control formats that are inaccessible to everyday users. In this work, we introduce \ourmodel, a video-to-video generation model that enables natural camera control through a single text prompt. Given a source video, its caption, and a simple text instruction describing the desired camera motion (e.g., “Turn the camera to the right.”), \ourmodel re-shoots the video from a novel camera trajectory specified by the instruction. We annotate a high quality multi-camera video dataset with natural language descriptions of camera movement for training, and design a novel dense prompt conditioning strategy and a text–camera alignment module for effective control. \revise{Extensive experiments show that \ourmodel attains strong visual quality and accurate camera control, with a 6.7\% decrease in FVD compared to the state-of-the-art approach while generalizing robustly across complex instructions.} \ourmodel represents a step toward more user-accessible and intuitive controlled video generation.
\end{abstract}
 
\vspace{-10pt}
\section{Introduction}\label{sec: intro}
\vspace{-5pt}
Recent advances in diffusion models \citep{ho2020denoising, ho2022classifier, song2021score, lipman2022flow} and video generation models \citep{yang2025cogvideox, yin2025causvid, wang2025lingen, blattmann2023stable, gupta2024photorealistic} have transformed visual content creation, enabling the synthesis of videos with remarkable realism and temporal consistency. With the emergence of commercial systems such as Sora \citep{brooks2024video} and Movie-Gen \citep{polyak2024movie}, everyday users can generate videos directly from text or images. To further support fine-grained user control, recent work has focused on controlled video generation, where additional modalities, such as optical flow, depth, or reference cues, are used to train control modules that guide the generation process \citep{yin2023dragnuwa, wang2024motionctrl, guo2023animatediff, hu2024animate}, enabling outputs that more closely reflect the users' intent.

One of the most defining characteristics of a video is its camera motion. Beyond depicting a visual scene, the way the camera moves conveys narrative intent, directs attention, and establishes spatial relationships. Camera trajectories shape how viewers perceive depth, movement, and continuity, making them essential to both the semantics and aesthetics of videos. Recent work has begun to explore camera-controlled video generation. MotionCtrl \citep{wang2024motionctrl} and CameraCtrl \citep{he2025cameractrl} condition the diffusion process on sequences of camera poses, generating videos whose camera movement follows a specified trajectory. FloVD \citep{jin2025flovd} synthesizes videos with complex camera motion using optical flow, while Motion Prompting \citep{geng2025motion} introduces the notion of motion prompts to define object dynamics within the scene. Despite these promising advances, two major limitations remain. First, most existing approaches focus on image-to-video (I2V) or text-to-video (T2V) generation. The important setting of video-to-video (V2V) generation, where existing footage is modified in post-production, has received limited attention. Second, the control signals used in current methods are often dense, complex, and impractical for everyday users. For example, CameraCtrl uses Plücker embeddings \citep{sitzmann2021light} to represent camera poses, while Motion Prompting \citep{geng2025motion} requires a control value for every pixel of every frame. These inputs demand expert knowledge to construct and are infeasible to author or edit for most users. Some newer efforts start to address the camera-controlled V2V generation problem \citep{bai2025recammaster, gu2025diffusion, van2024generative}, but existing solutions either do not support highly customized, arbitrary camera trajectories or still depend on control signals that are difficult for typical users to specify.

To address the challenges of camera-controlled V2V generation and to bridge the gap between effective control and user accessibility, we introduce \ourmodel, a model that enables camera-controlled video-to-video generation from a single text prompt (Fig.~\ref{fig:overview}). Given a source video, its caption, and a natural language instruction describing how the camera should move (e.g., \textit{``Turn the camera to the right."} or \textit{``Move right and forward while turning left."}), \ourmodel synthesizes a new video that preserves the original scene, objects, and dynamics, but shooting from a new camera trajectory described by the text instruction. We refer to this text instruction as a \textit{camera prompt}. \revise{To condition generation on a camera prompt, we adopt a dense conditioning strategy that conditions the diffusion model on a temporally resolved dense description of the intended motion. The bridge from a simple user instruction to this dense signal is an automated large language model (LLM) rewriter, which we apply at inference time to expand the camera prompt into two complementary internal representations: a set of dense, per-chunk textual descriptions of the camera motion, and a lightweight 6-DoF camera trajectory. \ourmodel therefore does not dispense with explicit camera parameters; it instead relocates the burden of specifying them from the user to the rewriter, whose reliability we quantify in Sec.~\ref{subsec:rewriter_reliability}. We further introduce a text-camera alignment module that aligns the camera prompt embeddings with the underlying camera motion parameters so that the two signals reinforce each other.} For training, we annotate the large scale synchronized multi-camera video dataset of \citet{bai2025recammaster} with text descriptions of camera motion. \ourmodel is based on the pre-trained text-to-video diffusion model Wan 2.1 \citep{wan2025wan}. Through extensive experiments and ablations, we show that \ourmodel generates videos with correct scene dynamics, high visual quality, and accurate camera motion, all while requiring the user to provide only a simple natural language instruction. We summarize our contributions:
\begin{itemize}
    \item \ourmodel enables camera-controlled video-to-video generation from only a simple natural language description of the desired camera motion, \revise{while improving visual quality with a $6.7\%$ reduction in FVD relative to the state-of-the-art method conditioned on complex camera trajectory parameters}.
    \item We introduce key architectural components such as dense conditioning and text-camera alignment module that make text-based camera control feasible.
    \item We annotate the high-quality multi-camera dataset of \citet{bai2025recammaster} with text descriptions of camera trajectory, which we hope will facilitate future research in this direction.
    \item \revise{We establish rigorous benchmarks for text-based camera control, quantifying rewriter robustness, visual quality on complex trajectories, and viewpoint fidelity against multi-view ground truth.}
\end{itemize}

\noindent Our project page is at \href{https://camprompt.github.io/}{\texttt{camprompt.github.io}}.

\section{Related Work}\label{sec: rel work}
\paragraph{Camera-controlled Video Generation} AnimateDiff \citep{guo2023animatediff} uses motion-specific LoRAs \citep{hu2022lora} to model camera movements. DragNUWA \citep{yin2023dragnuwa} injects motion using an optical flow-based representation. MotionCtrl \citep{wang2024motionctrl} and CameraCtrl \citep{he2025cameractrl} were among the first to enable customized camera trajectories in video generation. MotionCtrl conditions the diffusion process on sequences of camera poses represented by $3 \times 3$ rotation matrices and $3 \times 1$ translation vectors, while CameraCtrl over-parameterizes camera poses using Plücker embeddings for more expressive conditioning. CVD \citep{kuang2024collaborative} generates multiple synchronized videos with distinct camera trajectories. CamCo \citep{xu2024camco} enhances 3D consistency with an epipolar attention module. FloVD \citep{jin2025flovd} uses optical flow to encode complex camera motions, and Motion Prompting \citep{geng2025motion} leverages dense motion prompts along with depth cues for control. However, all of these methods focus on I2V or T2V generation and employ complex control formats. \gcdolly \citep{van2024generative} was the first to explore camera-controlled V2V generation, creating synthetic training data and fine-tuning Stable Video Diffusion \citep{blattmann2023stable} on the simulated data. \recammaster \citep{bai2025recammaster} produces a higher-quality synthetic dataset and proposes an improved video conditioning strategy. Trajectory-Attention \citep{xiao2025trajectory} and DaS \citep{gu2025diffusion} achieve similar goals by conditioning on 3D point tracks extracted from source videos. While these early efforts demonstrate compelling results, they still rely on dense and complex control signals that are difficult for users to construct in practice.

\vspace{-5pt}
\paragraph{Novel View Synthesis} Rather than training a control module on a pre-trained backbone, \revise{another paradigm recovers 3D information from the source video and renders the target with multi-view or 3D-conditioned diffusion models.} ReCapture \citep{zhang2025recapture} employs CAT3D \citep{gao2024cat3d} to generate individual frames for each target camera pose, and then trains LoRA layers on Stable Video Diffusion to produce the final video. CAT4D \citep{wu2025cat4d} extends CAT3D into the temporal domain, using a multi-view diffusion model to synthesize images corresponding to the target camera poses at target timestamps. A video is then reconstructed from the generated 4D multi-view representations. Several other approaches are developed along similar lines \citep{melaskyriazi2024im3d, voleti2024sv3d, zuo2024videomv}. However, these approaches rely on accurate 3D reconstruction and dense multi-view supervision, which can limit their applicability in scenarios where only a single-view video is available. They also require rendering each frame individually, making them computationally expensive.

\vspace{-2pt}
\section{Method}\label{sec: method}
\begin{figure*}[t]
    \centering
    \includegraphics[width=\textwidth]{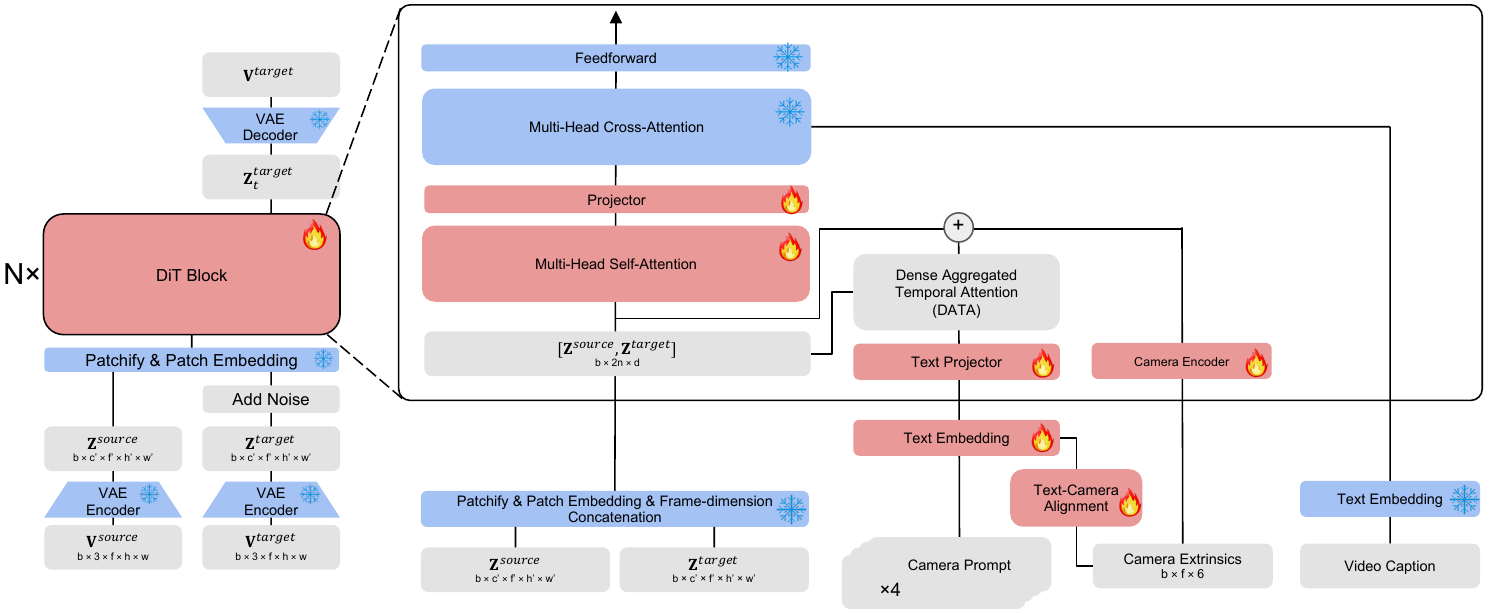}
    \caption{\textbf{\ourmodel Architecture} A latent diffusion model is trained to generate target video $\mathbf{V}^{target}$ conditioned on source video $\mathbf{V}^{source}$, caption $\textbf{T}^v$, dense target camera prompt $\mathbf{T}^c_{dense}$, target camera extrinsics trajectory $\mathcal{E}$. A Dense Aggregated Temporal Attention module and a Text-Camera Alignment module are designed to achieve high-quality camera prompt conditioning. }
    \label{fig:model_architecture}
    \vspace{-5pt}
\end{figure*}

Taking as input a source video $\mathbf{V}^{source} \in \mathbb{R}^{3 \times f \times h \times w}$ ($3$ channels, $f$ frames, spatial size $h \times w$), caption $\mathbf{T}^v$ of the source video, and a camera prompt $\mathbf{T}^c$, which is a text instruction of how the camera should move, \ourmodel generates a target video $\mathbf{V}^{target} \in \mathbb{R}^{3 \times f \times h \times w}$ with the same scene and dynamics as the source video, but shooting from a new camera trajectory described by the camera prompt. To this end, we modify a pre-trained text-to-video diffusion model with carefully designed conditioning modules on curated source-target video pairs, consistent with the paradigm of \recammaster \citep{bai2025recammaster} and \gcdolly \citep{van2024generative}. Fig.~\ref{fig:model_architecture} is an overview of the \ourmodel model architecture.

\subsection{Background}\label{subsec:background}
\paragraph{Diffusion Models and Flow Matching} \revise{Diffusion models \citep{ho2020denoising, sohl2015deep} synthesize data by learning to invert a gradual noising process. We adopt the flow matching formulation \citep{lipman2022flow}, which frames generation as a continuous time transport between a Gaussian prior and the data distribution and, rather than simulating a stochastic process, trains an ordinary differential equation that carries noise to data. Following rectified flow \citep{liu2022flow}, given a data sample $x_1 \sim q(x_1)$, noise $x_0 \sim \mathcal{N}(0, \mathbf{I})$, and a timestep $t \in [0, 1]$, an intermediate sample is defined as the linear interpolation}
\begin{equation}\label{eq:rf_intermediate}
    x_t = tx_1 + (1-t)x_0,
\end{equation}
\revise{and the model $\mathbf{u}_\theta(x_t, t)$ is trained to regress the constant target velocity}
\begin{equation}\label{eq:rf_target}
    v_t = \frac{\text{d}x_t}{\text{d}t} = x_1 - x_0
\end{equation}
\revise{under a least squares loss. At inference, a sample is drawn by integrating $\mathbf{u}_\theta$ from $x_0 \sim \mathcal{N}(0, \mathbf{I})$ to $x_1$.}

\vspace{-5pt}
\paragraph{Text-to-Video Generation} \revise{Video generation models are typically Latent Diffusion Models \citep{rombach2022high}: a variational autoencoder (VAE) \citep{kingma2013auto} encodes a video $\mathbf{V}$ into a latent $\mathbf{Z} \in \mathbb{R}^{c' \times f' \times h' \times w'}$ in which the diffusion model operates, and a VAE decoder reconstructs the sampled latent into pixels. To condition on a video caption $\mathbf{T}$, the flow model becomes $\mathbf{u}_{\theta}(\mathbf{Z}_t, \mathbf{T}, t)$, with the text injected via cross attention in a U-Net \citep{ronneberger2015u} or, as here, a
diffusion transformer (DiT) \citep{peebles2023scalable} backbone. We build on the pretrained Wan2.1-T2V-1.3B model \citep{wan2025wan}, whose architecture is shown in Appendix Fig.~\ref{fig:sup_base_architecture}.}

\vspace{-5pt}
\paragraph{Frame Dimension Video Conditioning} \revise{Since we target video-to-video generation, the DiT backbone must also take the source video as a condition. We adopt the frame-dimension conditioning of \recammaster \citep{bai2025recammaster}. Under the DiT framework, the latent at timestep $t$ is patchified and projected by an MLP into $n$ tokens of dimension $d$, and the transformer output is reshaped back into $\mathbb{R}^{c' \times f' \times h' \times w'}$ as the predicted velocity. To condition on the source video, the source video and noised target video latents are patchified and concatenated along the frame dimension,}
\begin{equation}
\begin{split}
    &\mathbf{Z}^{source} = \texttt{patchify}(\mathbf{Z}^{source}), \\
    &\mathbf{Z}^{target}_t = \texttt{patchify}(\mathbf{Z}^{target}_t)\\
    &\mathbf{Z}_t = [\mathbf{Z}^{source}, \mathbf{Z}^{target}_t]
\end{split}
\end{equation}
where $\mathbf{Z}_t \in \mathbb{R}^{2n \times d}$ is input to the diffusion model at timestep $t$. The self-attention modules within the DiT ensure that the generation process conditions on the source video tokens, and only the output tokens for the noised target video are reshaped into the predicted velocity of the target video for denoising. 

\subsection{Dense Camera Prompt Conditioning} \label{subsec:dense_camera_prompt_conditioning}
To generate a video whose camera trajectory aligns with the camera prompt, the model must be conditioned on the prompt text. %
Two key questions arise: in what form should this text be passed into the model, and how should the DiT architecture incorporate it into the generation process? A straightforward choice is to treat the camera prompt the same as the video caption, which cross-attends to the video tokens (Appendix Fig.~\ref{fig:sup_base_architecture}). %
While effective for global video caption, this form of conditioning is inherently sparse and lacks fine-grained temporal control. Camera prompts, however, require localized guidance that varies across different segments of the video. For example, in the instruction ``Move left and up, then move right and up.'', the camera for the first half of the video should follow the left–up motion, while the second half should instead move right–up.

Prior work \cite{gao2025seedance} demonstrates that dense captioning can enhance the instruction following capability of video generation models. Motivated by this observation, we adopt a dense conditioning strategy. %
Instead of a single global camera prompt, \ourmodel leverages $S$ dense camera prompts, each describing the desired camera motion for $\frac{1}{S}$ of the video frames. At inference time, the user still provides only a single camera prompt. This prompt is then expanded into the required dense format using a large language model (LLM)-based rewriter. We set $S=4$ in this work since using a moderate number of temporal segments consistently achieves the best performance. For example, the user input camera prompt ``Move left and up, then move right and up.'' is rewritten into four temporally ordered dense prompts, ``Move left and up.'', ``Move left and up.'', ``Move right and up.'', and ``Move right and up.'', each corresponding to the camera instruction for $1/4$ part of the video. We provide the prompt for the LLM rewriter in Appendix Fig.~\ref{fig:sup_rewriter_prompt_text}.

\begin{figure}[h]
  \centering
  \includegraphics[width=\linewidth]{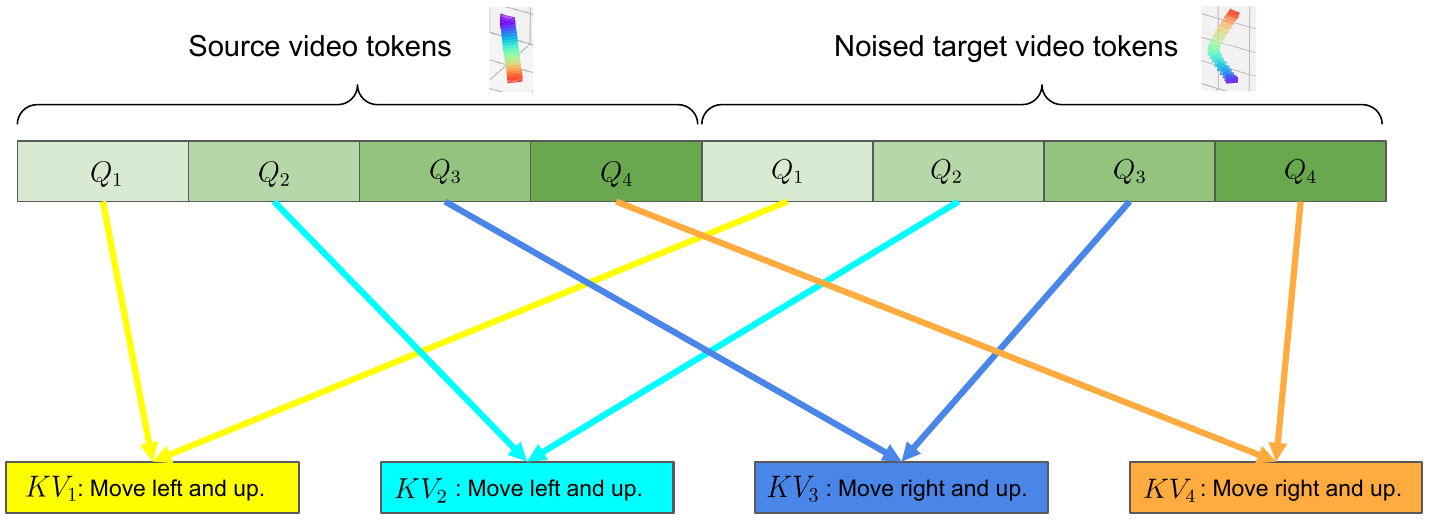}
  \caption{\textbf{DATA module.} The user-provided camera prompt is rewritten into four dense prompts. Both source and target video tokens are divided into four chunks, and the source–target pair for each chunk is concatenated and cross-attended with its corresponding camera prompt.}
  \label{fig:data_module}
  \vspace{-10pt}
\end{figure}

\paragraph{Dense Aggregated Temporal Attention (DATA)} To inject dense camera prompt information into the DiT model, we introduce the Dense Aggregated Temporal Attention (DATA) module (Fig.~\ref{fig:data_module}). Under Frame Dimension Video Conditioning (Sec.~\ref{subsec:background}), video tokens from both the source video and the noised target video are concatenated into a single sequence, with the source tokens in the first half and the target tokens in the second half. Since we use $S$ dense camera prompts, %
we divide both source and target video tokens into $S$ chunks. %
We concatenate the $i$-th source and target chunks and perform cross-attention with the $i$-th camera prompt text tokens. Formally, let $2n$ be the length of the concatenated video sequence, $S$ be the number of dense camera prompts, $Q$ be the attention query vectors for video tokens, and $K_i, V_i$ be the attention key and value vectors for the $i$-th camera prompt text tokens. Define binary masks $\delta_i\in\{0,1\}^{2n}$ for $i \in \{1,\ldots,S\}$
\begin{equation}\label{eq: data_mask}
\begin{split}
    \delta_i[k] = \mathbf{I}\left((i-1\big) \cdot n/S \le ( k\mod n\big) < i \cdot n/S \right)
\end{split}
\end{equation}
and ordered index sets $I_i = \{k\in\{0,\ldots,2n-1\}|\delta_i[k]=1\}$. The DATA cross-attention is defined as
\begin{equation}\label{eq: data}
\begin{split}
    &Q_i = Q[I_i,:] \text{, }
    \text{\texttt{attn}}_i = \text{\texttt{softmax}}\left( \frac{Q_i^T K_i}{\sqrt{d}}\right)V_i\\
\end{split}
\end{equation}
so that the $i$-th video chunk attends only to the $i$-th camera prompt.

\subsection{Simple 6-DoF Camera Extrinsics Conditioning} \label{subsec:6dof_camera_extrinsics_conditioning}
\revise{Although dense prompts strengthen instruction following and improve visual quality, the information they convey about the camera itself remains sparse. Similar to ControlNet \citep{zhang2023adding}, existing camera control methods condition on signals that specify a value at every pixel of every frame, such as Pl\"ucker embeddings \citep{sitzmann2021light, he2025cameractrl, xu2024camco} or optical flow maps \citep{jin2025flovd}. In contrast, our four dense prompts ($S=4$) are orders of magnitude sparser. Simply raising $S$ does not resolve this: each segment then spans less motion, and the rewriter must decompose a single instruction into a larger set of mutually consistent prompts.}

\begin{figure}[h]
  \centering
  \includegraphics[width=\linewidth]{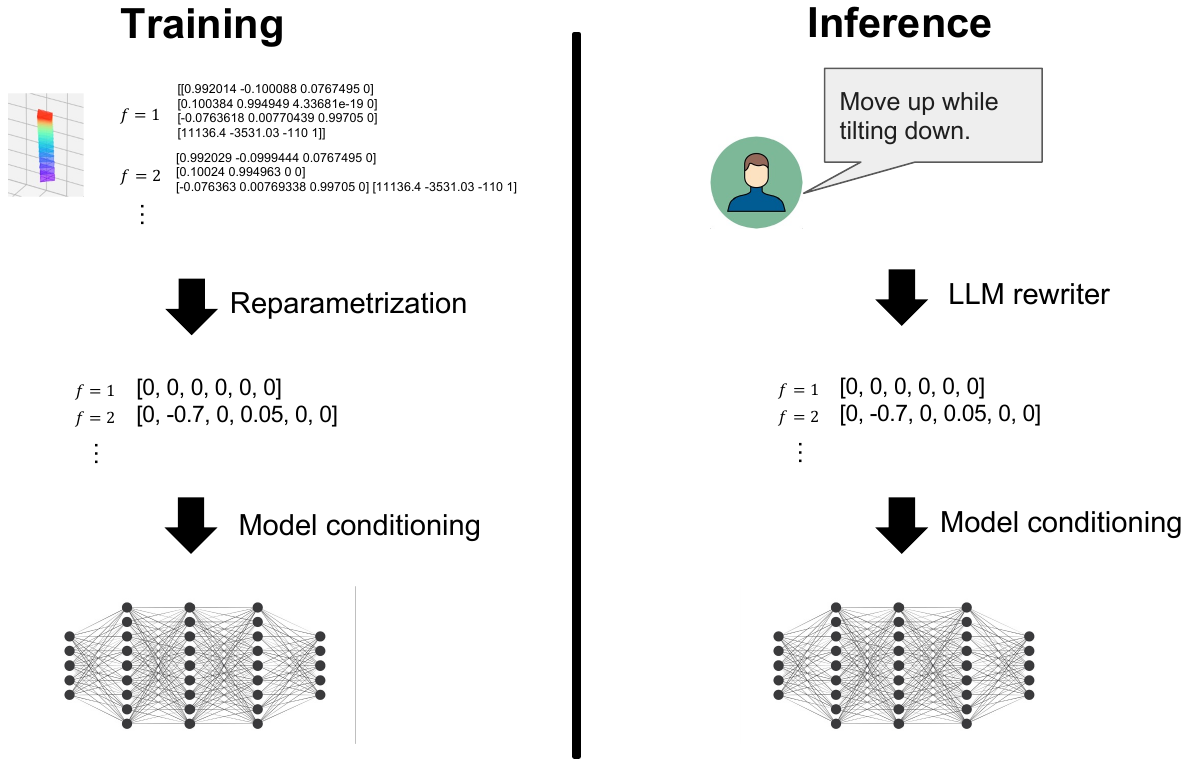}
  \caption{\textbf{6-DoF Camera Extrinsics Conditioning.} During training, the $4 \times 4$ homogeneous matrix camera extrinsics are reparametrized into the 6-DoF values for model conditioning. During inference, a rewriter translates the camera prompt into a trajectory of 6-DoF camera poses.}
  \label{fig:training_inference_diff}
  \vspace{-5pt}
\end{figure}

To provide more accurate control signals, we incorporate camera extrinsic parameters as an additional conditioning input alongside camera prompts during training. At inference time, however, the user is still only required to provide a single camera prompt. %
To obtain camera extrinsic parameters from user's camera prompt during inference, we design another LLM rewriter that translates the user’s prompt into the per-frame camera extrinsics of the target video. For reliable translation, the camera parameterization must be simple enough for an LLM to confidently infer numerical values from textual descriptions such as ``Move up while tilting down.'' We therefore adopt the standard 6-DoF rigid-body transformation $SE(3)$, represented by six parameters: \textit{roll, pitch, yaw, x, y, z}. During training, the 6-DoF camera trajectory $\mathcal{E} \in \mathbb{R}^{f \times 6}$ is encoded by a learnable camera encoder \citep{he2025cameractrl, bai2025recammaster} and passed into the DiT model (Fig.~\ref{fig:model_architecture}). At inference, the LLM rewriter (Appendix Fig.~\ref{fig:sup_rewriter_prompt_camera}) produces the corresponding trajectory $\mathcal{E}^{rewrite} \in \mathbb{R}^{f \times 6}$ from the user’s prompt %
(Fig.~\ref{fig:training_inference_diff}). \revise{Because these six parameters map directly onto the semantics people use to describe camera movement, an LLM can infer a plausible sequence of poses from a plain instruction.} We use \texttt{Gemini-2.5-flash} for both dense camera prompt rewriting (Sec.~\ref{subsec:dense_camera_prompt_conditioning}) and 6-DoF camera extrinsics rewriting\revise{, and quantify its reliability in Sec.~\ref{subsec:rewriter_reliability} and Appendix Sec.~\ref{sec:supp_rewriter_robustness}.}

\vspace{-5pt}
\paragraph{\revise{Coordinate and Normalization Conventions}}
\revise{Each pose is expressed relative to the source camera at its first frame rather than to a global world origin. A pose comprises six numbers: three translations $[x, y, z]$ and three Euler angles $[\mathrm{roll}, \mathrm{pitch}, \mathrm{yaw}]$. We use a convention that frees the rewriter from estimating the absolute magnitude of an instruction such as ``move right'': translation is normalized to $[0,1]$ and a standard angular range is assumed, so the rewriter need only specify the shape and direction of the motion. Appendix Sec.~\ref{sec:supp_conventions} provides the full derivation.}

\subsection{Text-Camera Alignment} \label{subsec:text_camera_alignment}
As illustrated in Fig.~\ref{fig:model_architecture}, each dense camera prompt is embedded into a sequence of tokens using a text encoder (T5~\cite{raffel2020exploring} in our case), which is then processed by the DATA module (Sec.~\ref{subsec:dense_camera_prompt_conditioning}). In parallel, the 6-DoF camera extrinsics of each frame are projected into a $d$-dimensional embedding through a learnable camera encoder and added to the video token embeddings. While these two modalities are embedded independently by the model, we find it beneficial to explicitly align the camera prompt embeddings with the corresponding camera extrinsics. This encourages the text encoder to %
more accurately reflect camera motion semantics.

Let $\textbf{T}^c_{dense} = \{\textbf{T}^c_1, \ldots, \textbf{T}^c_S\}$ denote the $S$ dense camera prompts, and let $\mathcal{E} \in \mathbb{R}^{f \times 6}$ be the 6-DoF camera extrinsics trajectory for a target video of $f$ frames. We train a regression model $\mathbf{g}$ to predict the extrinsics of each video segment from the corresponding camera prompt embedding. For the $i$-th chunk, we use the mean-pooled T5 embedding of $\mathbf{T}^c_i$ and predict a sequence of $\frac{f}{S}$ camera poses $\textbf{g}\Big(\text{T5}\big(\textbf{T}^c_i\big)\Big) \in \mathbb{R}^{\frac{f}{S} \times 6}$.
The alignment loss is then defined as
\begin{equation}
    \mathcal{L}_{align} = \frac{1}{S} \sum_{i=1}^S \Big\Vert \textbf{g}\Big(\text{T5}\big(\textbf{T}^c_i\big)\Big) - \mathcal{E}\Big[\big(i-1\big)\frac{f}{S}:i\frac{f}{S}\Big] \Big\Vert^2_2.
\end{equation}
In practice, $\textbf{g}$ is implemented as an MLP $\textbf{g}: \mathbb{R}^d \rightarrow \mathbb{R}^{\frac{f}{S} \times 6}$, where $d$ is the text embedding dimension. We provide an ablation in Sec.~\ref{subsec:ablations} comparing this alignment strategy to alternative designs of $\mathbf{g}$.

\subsection{Loss Function}
Let $\mathbf{V}^{source}$ be the source video, $\mathbf{V}^{target}$ be the target video, $\mathbf{T}^v$ be the source video caption, $\textbf{T}^c_{dense} = \{\textbf{T}^c_1, \ldots, \textbf{T}^c_S\}$ be the dense camera prompts describing the camera motion of the target video, and $\mathcal{E}$ be the 6-DoF camera trajectory of the target video, we train \ourmodel to generate the target video with the following loss
\begin{equation}
\begin{split}
\min_{\theta}~ & (1-\alpha) \cdot 
\mathbb{E}_{t, \mathbf{V}^{source}, \mathbf{V}^{target}_0, \mathbf{V}^{target}_1, \mathbf{T}^v, \textbf{T}^c_{dense}, \mathcal{E}} \\
& \Big\Vert \mathbf{u}_{\theta}\big( t, \mathbf{V}^{target}_t, \mathbf{V}^{source}, \mathbf{T}^v, \textbf{T}^c_{dense}, \mathcal{E} \big) 
- \mathbf{X}^{target}_t \Big\Vert^2_2 \\
& + \alpha \cdot \mathcal{L}_{align}
\end{split}
\end{equation}

where $\mathbf{u}_{\theta}$ is the \ourmodel DiT model, $t \in [0,1]$ is diffusion timestep, and $\alpha$ balances the flow matching loss with the text-camera alignment loss. As in standard rectified flow, $\mathbf{V}^{target}_0$ is sampled as random noise, $\mathbf{V}^{target}_1 = \mathbf{V}^{target}$, and the intermediate state $\mathbf{V}^{target}_t$ and the flow target $\mathbf{X}^{target}_t$ follow Eq.~\ref{eq:rf_intermediate} and Eq.~\ref{eq:rf_target}.

While $\mathbf{u}_{\theta}$ is trained with both dense camera prompts $\mathbf{V}^c_{dense}$ and camera extrinsics $\mathcal{E}$, at inference time, the user only needs to provide a simple camera prompt $\mathbf{T}^c$. Two LLM rewriters translate $\mathbf{T}^c$ into $\mathbf{T}^c_{dense}$ and an extrinsics trajectory $\mathcal{E}^{rewrite}$ (Fig.~\ref{fig:training_inference_diff}), which are then passed into $\mathbf{u}_{\theta}$.

\subsection{Training Data} \label{subsec:training_data}
We train \ourmodel on the high-quality multi-view video dataset from \recammaster \citep{bai2025recammaster}. The dataset contains 136K videos with diverse scenes rendered in Unreal Engine 5. For each scene, 10 videos are generated with different camera trajectories (Appendix Fig.~\ref{fig:sup_dataset_demo}). During training, one pair of videos is sampled from the same scene, one as source and one as target. Each camera trajectory in this dataset is a sequence of camera poses denoted by $4 \times 4$ homogeneous transformation matrices, one for each frame. We convert each transformation matrix into 6-DoF values as input to our model (Fig.~\ref{fig:training_inference_diff}). For camera prompts conditioning, we annotate each video with
4 dense camera prompts, each describing the camera motion over one quarter of the video in natural language. Appendix Fig.~\ref{fig:sup_trainingprompt_demo} shows an example of dense camera prompts used for training. For more details of the dataset and our annotation we refer to Appendix Sec.~\ref{sec:supp_trainingdata}.

\vspace{-5pt}
\section{Experiments}\label{sec: exps}
\subsection{Experimental Setup}
\paragraph{Evaluation Dataset} \revise{Our main comparison uses $1000$ high quality Shutterstock videos. Each method re-shoots every source video under one of $10$ target camera trajectories (Appendix Fig.~\ref{fig:sup_10_trajs}), yielding $1000$ generated videos per method over which the metrics are computed. We first report quantitative comparisons on ten base trajectories because several baselines support only simple motions; the more complex trajectories that \ourmodel is designed for are evaluated quantitatively in Sec.~\ref{subsec:arbitrary_control}. Implementation details are given in Appendix Sec.~\ref{sec:supp_trainingdetails}.}

\paragraph{Evaluation metrics}
\revise{To assess visual quality, we use three metrics: CLIP-T, the CLIP~\citep{radford2021learning} similarity between each generated frame and the video caption; CLIP-F, the CLIP similarity between neighboring frames; and Fréchet Video Distance (FVD)~\citep{unterthiner2018towards}, which measures distributional match between source videos and generated videos. To verify that a generated video still depicts the same scene as its source, we report CLIP-V, the CLIP similarity between source and generated frames at matching times. Finally, to quantify how faithfully the camera obeys the instruction, we report TransErr and RotErr~\citep{he2025cameractrl}: we run COLMAP~\citep{schonberger2016structure} on each generated video to recover its camera trajectory, compare it with the intended one, and average the translation and rotation angle distance over frames. Appendix Sec.~\ref{sec:supp_metrics} specifies the exact protocol.}

\vspace{-5pt}
\subsection{Comparison with State-of-the-Art Methods} \label{subsec:baseline_comparisons}
\vspace{-5pt}
\revise{We compare \ourmodel against five methods (Tab.~\ref{table:baseline}). \textonlyzeroshot uses the image-to-video mode of our base model, Wan 2.1~\citep{wan2025wan}, to condition the generation on the source video's first frame, with the camera prompt appended to the caption. \recammaster (Ground Truth)~\citep{bai2025recammaster} is conditioned on the ground truth $f{\times}4{\times}4$ target extrinsics, whereas \recammaster (Rewriter) obtains those extrinsics from the prompt via an LLM rewriter. \gcdolly~\citep{van2024generative} and \das~\citep{gu2025diffusion} both receive the ground truth extrinsics in the format their model requires as well. \ourmodel, by contrast, is given only a simple camera prompt.}

\begin{table*}[t]
\centering
\begin{tabular}{@{}ccccccc@{}}
\toprule
Method          & CLIP-T $\uparrow$   & CLIP-F $\uparrow$   & CLIP-V $\uparrow$   & FVD $\downarrow$   & TransErr $\downarrow$     & RotErr $\downarrow$        \\ \midrule
\textonlyzeroshot \cite{wan2025wan}                  & \textbf{26.92}          & \textbf{99.57}          & 96.42                   & 90.96                   & 0.70                   & 0.24                   \\
\recammaster \cite{bai2025recammaster}  (Ground Truth) & 26.51                   & \textit{\textbf{99.56}} & \textit{\textbf{97.04}} & \textit{\textbf{84.44}} & \textbf{0.48}          & \textit{\textbf{0.13}} \\
\recammaster \cite{bai2025recammaster} (Rewriter)      & 26.22                   & 99.51                   & 96.18                   & 110.72                  & 0.67                   & 0.17                   \\
\gcdolly \cite{van2024generative}                         & 24.81                   & 98.33                   & 92.44                   & 360.82                  & 0.52                   & 0.19                   \\
\das \cite{gu2025diffusion}                        & 26.23                   & 99.35                   & 94.91                   & 218.46                  & 0.55                   & \textbf{0.12}          \\ \midrule
Ours                        & \textit{\textbf{26.61}} & \textit{\textbf{99.56}} & \textbf{97.13}          & \textbf{78.80}          & \textit{\textbf{0.50}} & \textit{\textbf{0.13}} \\ \bottomrule
\end{tabular}
\caption{\textbf{Quantitative evaluation of \ourmodel with state-of-the-art baselines.} For each metric, the best performing method is \textbf{boldfaced}, while the second best performing method is \textbf{\textit{italicized}}.} 

\label{table:baseline}
\vspace{-10pt}
\end{table*}
\begin{table}[t]\centering\footnotesize
\setlength{\tabcolsep}{1.4pt}
\begin{tabular}{@{}lcccc@{}}
\toprule
Method ($N{=}500$) & CLIP-T $\uparrow$ & CLIP-F $\uparrow$ & CLIP-V $\uparrow$ & FVD$_{500}\downarrow$ \\
\midrule
Ours        & \textbf{26.53} & \textbf{99.55} & \textbf{97.18} & \textbf{114.50} \\
\recammaster (Ground Truth) & 26.23          & 99.47          & 96.30          & 150.98 \\
\recammaster (Rewriter)      & 26.23          & 99.51          & 96.41          & 145.59 \\
\bottomrule
\end{tabular}
\caption{\revise{\textbf{Complex trajectory benchmark.} Visual quality metrics on $25$ complex and compound trajectories across $N{=}500$ Shutterstock videos on the shared Wan2.1-T2V-1.3B backbone.}}
\label{tab:e3}
\vspace{-15pt}
\end{table}

\revise{\ourmodel attains the best or second best score on every metric across the $1000$ test videos (Tab.~\ref{table:baseline}). It obtains the lowest FVD, and, despite receiving only a short text description, its TransErr and RotErr are comparable to those of \recammaster (Ground Truth), which is conditioned on the full ground truth camera parameters. Its strong CLIP-T and CLIP-V scores further indicate that the generated videos remain faithful both to the video caption (the other textual condition; Fig.~\ref{fig:model_architecture}) and to the source scene.}

\revise{Qualitatively (Appendix Fig.~\ref{fig:baseline_comparisons}, Fig.~\ref{fig:sup_more_comparisons}), \ourmodel is faithful to the camera motion with fewer artifacts then \recammaster (Ground Truth). \recammaster (Rewriter), by contrast, fails to follow the target trajectory, suggesting that its control format is too intricate to be recovered reliably by a rewriter that maps user prompts into the required parameters. \textonlyzeroshot produces arbitrary dynamics and incorrect camera angles, while \gcdolly and \das exhibit artifacts and temporal inconsistencies (though we note that these two methods build on different base models).}

\revise{In addition to computing the FVD between the source videos and the generated videos, we also evaluate the generated videos against the ground truth target videos for agreement with the intended new viewpoint and the fidelity of the generated camera trajectory. We report that study in Appendix Sec.~\ref{sec:supp_e5}.

We also introduce two complementary metrics for measuring the consistency with the source scene (Appendix Sec.~\ref{sec:supp_preservation}). DINO-V replaces CLIP features with DINOv2 \cite{oquab2023dinov2} representations, and is a more discriminative measure than CLIP-V. FlowCorr correlates the temporal profile of optical flow magnitude between source and generated video, testing whether the dynamics of the original scene survive the re-shoot; it cleanly separates methods that are genuinely faithful to the source ($\sim\!0.35$) from those that are not (\textonlyzeroshot ($0.13$), \gcdolly and \das ($\sim\!0.01$)). Under both measures \ourmodel ranks alongside \recammaster with ground truth extrinsics, indicating that our simple text condition preserves source content as effectively as explicit trajectory conditioning (Appendix Tab.~\ref{tab:preservation}).}

\vspace{-5pt}
\subsection{Ablation Study on Our Model Design} \label{subsec:ablations}
\begin{table*}[]
\begin{tabular}{@{}cccccc@{}}
\toprule
Method    & CLIP-T $\uparrow$ & CLIP-F $\uparrow$    & CLIP-V $\uparrow$   & FVD $\downarrow$   & \# Failures $\downarrow$ \\ \midrule
Camera prompt only                                             & 26.46                   & 99.49          & 96.16                   & 115.60                  & 143         \\
6-DoF camera extrinsics only                                   & \textbf{26.67}          & 99.55          & \textbf{97.21}          & \textbf{78.26}          & 108         \\
Camera prompt + Camera extrinsics                              & 26.51                   & \textit{99.56} & 96.97                   & 85.65                   & 81          \\
Camera prompt + Camera extrinsics + Relative regression        & 26.48                   & 99.53          & 96.72                   & 103.03                  & \textit{74} \\
Camera prompt + Camera extrinsics + Relative classification    & 26.45                   & 99.51          & 96.47                   & 111.84                  & 75          \\ \midrule
Camera prompt + Camera extrinsics + Absolute regression & \textit{\textbf{26.61}} & \textbf{99.57} & \textit{\textbf{97.13}} & \textit{\textbf{78.80}} & \textbf{60} \\ \bottomrule
\end{tabular}
\caption{\textbf{Ablation study.} Ablation on various \ourmodel model components and design. \#Failures \revise{counts} the generated videos with \revise{severe} artifacts \revise{or} inconsistencies out of the 1000 test \revise{cases; see Appendix Sec.~\ref{sec:supp_failure_rubric} for the rubric and automatic detector.} The last row corresponds to our final model.}
\label{table:ablation}
\vspace{-15pt}
\end{table*}
\revise{We ablate the key components of \ourmodel (Tab.~\ref{table:ablation}): variants that condition only on the dense camera prompts (Sec.~\ref{subsec:dense_camera_prompt_conditioning}), only on the 6-DoF extrinsics (Sec.~\ref{subsec:6dof_camera_extrinsics_conditioning}), and on both but without the text--camera alignment module (Sec.~\ref{subsec:text_camera_alignment}); we also compare with alternative alignment designs that regress absolute or relative extrinsics, or predict relative extrinsics by classification. Full details are in Appendix Sec.~\ref{sec:supp_ablation_alignment_module}.}

The \#Failures column reports how many of the $1000$ generated videos contain a severe failure. We deem a video a failure if it exhibits a large visual artifact, such as a badly deformed subject or an object that duplicates or vanishes, or if it plainly ignores the requested camera motion or loses the content of the source scene. Each video is judged against a fixed written rubric, provided in Appendix Sec.~\ref{sec:supp_failure_rubric} together with an automatic detector that reproduces these counts. While the $6$-DoF-only variant appears to match the full model on some metrics, a paired comparison over identical source videos reveals no statistically reliable difference on any CLIP metric ($p{=}0.93$, $0.16$, and $0.70$ for CLIP-V, CLIP-T, and CLIP-F, respectively). The gap in severe failures, by contrast, is large and reliable: $6.0\%$ for the full model versus $10.8\%$ for the $6$-DoF-only variant (Fisher's exact test, $p{=}1.4\times10^{-4}$). The complete analysis is given in Appendix Sec.~\ref{sec:supp_failure_rubric}.

Adding the text-camera alignment module further improves performance, and the choice of alignment strategy makes a notable difference. Predicting relative extrinsics via regression or classification yields moderate improvements, but our full model, \revise{which conditions} on both text and camera extrinsics and \revise{aligns them} through absolute regression, achieves the best overall balance with \revise{the} fewest failure cases. These results demonstrate that jointly conditioning on both modalities and explicitly aligning the two embeddings is critical for robust and high-quality camera-controlled video-to-video generation from text prompts.

\begin{figure}[t]
  \centering
  
  \includegraphics[width=\linewidth]{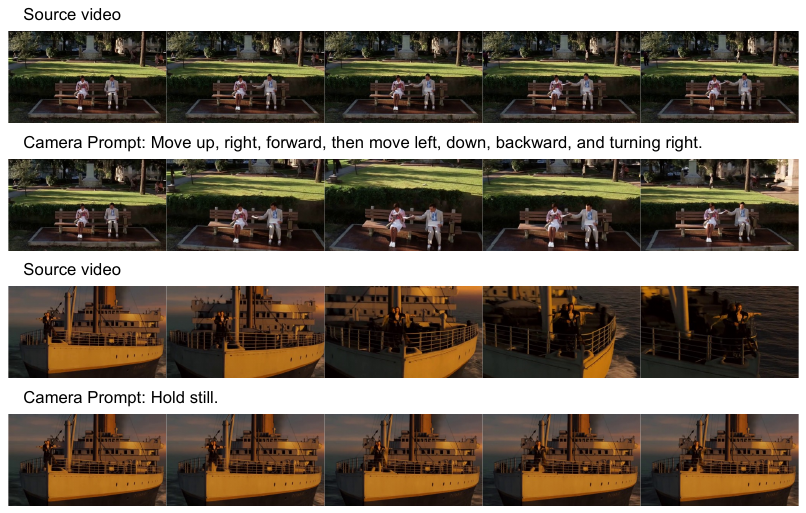}
  \caption{\textbf{Arbitrary camera control from natural language instruction.} For each video, the camera prompt is the only input for camera control information. Video captions are omitted for simplicity.}
  \label{fig:arbitrary_control}
  \vspace{-10pt}
\end{figure}

\vspace{-5pt}
\subsection{\revise{LLM Rewriter Reliability and Cost}}
\label{subsec:rewriter_reliability}
\vspace{-2pt}

\revise{
Since the user provides only a text prompt, the LLM rewriter is responsible for translating the
instruction into an explicit camera trajectory, making its reliability an important component of
the system. We use \texttt{gemini-2.5-flash} with a few-shot prompt that outputs the trajectory as
a sequence of six camera parameters (Appendix Fig.~\ref{fig:sup_rewriter_prompt_camera}). 

We evaluate the rewriter on a benchmark of $280$ camera instructions spanning five categories. For the ten preset instructions, all responses are successfully parsed and all resulting trajectories move in the intended direction. The rewriter remains reliable for more challenging languages, achieving $98.2\%$ accuracy on $100$ manually authored paraphrases and $98.8\%$ on $100$ compound instructions such as \textit{``Move left, then tilt up.''} (Appendix Tab.~\ref{tab:rewriter_main}). The remaining errors primarily occur for instructions that do not specify a well-defined camera trajectory. Underspecified prompts such as \textit{``Make it more cinematic.''} admit multiple plausible interpretations and consequently exhibit more variations than well-specified camera instructions. We also observe a distinct failure mode for terminology describing optical rather than geometric camera operations: e.g., \textit{``rack focus''} induces unintended camera motion in approximately $60\%$ of queries. These cases fall outside the well-specified camera motion targeted by our method, but illustrate an important limitation when unconstrained natural language prompts are used.

The cost of rewriting is small relative to video synthesis. A single rewriter call takes a median of $13.6$\,s, compared with approximately $6$ minutes for diffusion sampling ($<5\%$ additional latency). %
Appendix Sec.~\ref{sec:supp_rewriter_robustness} provides the complete benchmark and additional analysis.
}

\subsection{Complex Camera Trajectories} \label{subsec:arbitrary_control}
\vspace{-5pt}
\revise{\ourmodel can re-shoot a video along an arbitrary camera trajectory specified purely in natural language. \gcdolly~\citep{van2024generative} and \recammaster~\citep{bai2025recammaster} likewise support complex trajectories, but require a full $4 \times 4$ matrix for every frame and impractical for users to author. \ourmodel removes this barrier by taking only a text prompt describing the desired camera motion. Fig.~\ref{fig:arbitrary_control} and Appendix Fig.~\ref{fig:sup_more_arbitrary_controls} illustrates arbitrary trajectories generated from text. Remarkably, even when the source video exhibits nontrivial camera movement, a minimal instruction such as \textit{“Hold still.”} allows the model to produce a stabilized output with a fixed camera position. Such text-driven interface could naturally support downstream tasks such as video stabilization~\citep{guilluy2021video}, outpainting~\citep{dehan2022complete, wang2024your}, and 3D reconstruction~\citep{hane2013joint}, which we leave to future work.

For quantitative comparison, we construct a benchmark of $25$ complex trajectories that combine several movements, such as "Push in, move left, then rise up." We evaluate on $500$ Shutterstock videos and compare against \recammaster (both Ground Truth and Rewriter) since they share the same Wan2.1 backbone with our model; any difference therefore reflects the method rather than the underlying base model. \ourmodel achieves the best score on all three CLIP metrics and the lowest FVD of $114.5$, compared to $151.0$ and $145.6$ (Tab.~\ref{tab:e3}). Therefore, on these more demanding motions, describing the camera in text matches or exceeds supplying the trajectory directly. We evaluate this benchmark on visual quality alone because monocular structure-from-motion registers too few frames on complex, large-amplitude motion to estimate camera error reliably. Camera fidelity is instead quantified on the simple presets (Tab.~\ref{table:baseline}) and against the ground truth target views (Appendix Tab.~\ref{tab:e5}).

}

\vspace{-5pt}
\section{Conclusion}\label{sec: conclusion}
\vspace{-5pt}
We present \ourmodel, a model that re-shoots a video along a new camera trajectory given only the source video, its caption, and a natural language camera prompt. \ourmodel couples dense camera prompt conditioning with lightweight 6-DoF extrinsics and a text-camera alignment module, and relies on LLM rewriters to translate a single user instruction into these internal control signals. To train it, we annotate a high quality multi-view video dataset with text descriptions of camera motion, which we hope will support future research on text-driven camera control. Extensive experiments and ablations show that \ourmodel produces high quality, temporally consistent videos with accurate camera motion and strong fidelity, while supporting complex, customizable trajectories without any elaborate conditioning signal, representing an important step toward more accessible and intuitive video generation.

{
    \small
    \bibliographystyle{ieeenat_fullname}
    \bibliography{main}

\begin{thebibliography}{54}
\providecommand{\natexlab}[1]{#1}
\providecommand{\url}[1]{\texttt{#1}}
\expandafter\ifx\csname urlstyle\endcsname\relax
  \providecommand{\doi}[1]{doi: #1}\else
  \providecommand{\doi}{doi: \begingroup \urlstyle{rm}\Url}\fi

\bibitem[Bai et~al.(2025)Bai, Xia, Fu, Wang, Mu, Cao, Liu, Hu, Bai, Wan,
  et~al.]{bai2025recammaster}
Jianhong Bai, Menghan Xia, Xiao Fu, Xintao Wang, Lianrui Mu, Jinwen Cao, Zuozhu
  Liu, Haoji Hu, Xiang Bai, Pengfei Wan, et~al.
\newblock Recammaster: Camera-controlled generative rendering from a single
  video.
\newblock In \emph{ICCV}, 2025.

\bibitem[Blattmann et~al.(2023)Blattmann, Dockhorn, Kulal, Mendelevitch,
  Kilian, Lorenz, Levi, English, Voleti, Letts, et~al.]{blattmann2023stable}
Andreas Blattmann, Tim Dockhorn, Sumith Kulal, Daniel Mendelevitch, Maciej
  Kilian, Dominik Lorenz, Yam Levi, Zion English, Vikram Voleti, Adam Letts,
  et~al.
\newblock Stable video diffusion: Scaling latent video diffusion models to
  large datasets.
\newblock \emph{arXiv preprint arXiv:2311.15127}, 2023.

\bibitem[Brooks et~al.(2024)Brooks, Peebles, Holmes, DePue, Guo, Jing, Schnurr,
  Taylor, Luhman, Luhman, et~al.]{brooks2024video}
Tim Brooks, Bill Peebles, Connor Holmes, Will DePue, Yufei Guo, Li Jing, David
  Schnurr, Joe Taylor, Troy Luhman, Eric Luhman, et~al.
\newblock Video generation models as world simulators.
\newblock 2024.

\bibitem[Dehan et~al.(2022)Dehan, Van~Ranst, Vandewalle, and
  Goedem{\'e}]{dehan2022complete}
Lo{\"\i}c Dehan, Wiebe Van~Ranst, Patrick Vandewalle, and Toon Goedem{\'e}.
\newblock Complete and temporally consistent video outpainting.
\newblock In \emph{2022 IEEE/CVF Conference on Computer Vision and Pattern
  Recognition Workshops (CVPRW)}, pages 686--694. IEEE, 2022.

\bibitem[Duan et~al.(2024)Duan, You, Wang, Chen, Wu, Qian, and
  Huang]{duan2024diffsynth}
Zhongjie Duan, Lizhou You, Chengyu Wang, Cen Chen, Ziheng Wu, Weining Qian, and
  Jun Huang.
\newblock Diffsynth: Latent in-iteration deflickering for realistic video
  synthesis.
\newblock In \emph{Joint European Conference on Machine Learning and Knowledge
  Discovery in Databases}, 2024.

\bibitem[Falcon and {The PyTorch Lightning
  team}(2019)]{Falcon_PyTorch_Lightning_2019}
William Falcon and {The PyTorch Lightning team}.
\newblock {PyTorch Lightning}, 2019.

\bibitem[Gao* et~al.(2024)Gao*, Holynski*, Henzler, Brussee, Martin-Brualla,
  Srinivasan, Barron, and Poole*]{gao2024cat3d}
Ruiqi Gao*, Aleksander Holynski*, Philipp Henzler, Arthur Brussee, Ricardo
  Martin-Brualla, Pratul~P. Srinivasan, Jonathan~T. Barron, and Ben Poole*.
\newblock Cat3d: Create anything in 3d with multi-view diffusion models.
\newblock \emph{NeurIPS}, 2024.

\bibitem[Gao et~al.(2025)Gao, Guo, Hoang, Huang, Jiang, Kong, Li, Li, Li, Li,
  et~al.]{gao2025seedance}
Yu Gao, Haoyuan Guo, Tuyen Hoang, Weilin Huang, Lu Jiang, Fangyuan Kong, Huixia
  Li, Jiashi Li, Liang Li, Xiaojie Li, et~al.
\newblock Seedance 1.0: Exploring the boundaries of video generation models.
\newblock \emph{arXiv preprint arXiv:2506.09113}, 2025.

\bibitem[Geng et~al.(2025)Geng, Herrmann, Hur, Cole, Zhang, Pfaff,
  Lopez-Guevara, Aytar, Rubinstein, Sun, et~al.]{geng2025motion}
Daniel Geng, Charles Herrmann, Junhwa Hur, Forrester Cole, Serena Zhang, Tobias
  Pfaff, Tatiana Lopez-Guevara, Yusuf Aytar, Michael Rubinstein, Chen Sun,
  et~al.
\newblock Motion prompting: Controlling video generation with motion
  trajectories.
\newblock In \emph{CVPR}, 2025.

\bibitem[Gu et~al.(2025)Gu, Yan, Lu, Li, Dou, Si, Dong, Liu, Lin, Liu,
  et~al.]{gu2025diffusion}
Zekai Gu, Rui Yan, Jiahao Lu, Peng Li, Zhiyang Dou, Chenyang Si, Zhen Dong,
  Qifeng Liu, Cheng Lin, Ziwei Liu, et~al.
\newblock Diffusion as shader: 3d-aware video diffusion for versatile video
  generation control.
\newblock In \emph{Proceedings of the Special Interest Group on Computer
  Graphics and Interactive Techniques Conference Conference Papers}, pages
  1--12, 2025.

\bibitem[Guilluy et~al.(2021)Guilluy, Oudre, and Beghdadi]{guilluy2021video}
Wilko Guilluy, Laurent Oudre, and Azeddine Beghdadi.
\newblock Video stabilization: Overview, challenges and perspectives.
\newblock \emph{Signal Processing: Image Communication}, 90:\penalty0 116015,
  2021.

\bibitem[Guo et~al.(2024)Guo, Yang, Rao, Liang, Wang, Qiao, Agrawala, Lin, and
  Dai]{guo2023animatediff}
Yuwei Guo, Ceyuan Yang, Anyi Rao, Zhengyang Liang, Yaohui Wang, Yu Qiao,
  Maneesh Agrawala, Dahua Lin, and Bo Dai.
\newblock Animatediff: Animate your personalized text-to-image diffusion models
  without specific tuning.
\newblock \emph{ICLR}, 2024.

\bibitem[Gupta et~al.(2024)Gupta, Yu, Sohn, Gu, Hahn, Li, Essa, Jiang, and
  Lezama]{gupta2024photorealistic}
Agrim Gupta, Lijun Yu, Kihyuk Sohn, Xiuye Gu, Meera Hahn, Fei-Fei Li, Irfan
  Essa, Lu Jiang, and Jos{\'e} Lezama.
\newblock Photorealistic video generation with diffusion models.
\newblock In \emph{ECCV}, 2024.

\bibitem[Hane et~al.(2013)Hane, Zach, Cohen, Angst, and
  Pollefeys]{hane2013joint}
Christian Hane, Christopher Zach, Andrea Cohen, Roland Angst, and Marc
  Pollefeys.
\newblock Joint 3d scene reconstruction and class segmentation.
\newblock In \emph{CVPR}, 2013.

\bibitem[He et~al.(2025)He, Xu, Guo, Wetzstein, Dai, Li, and
  Yang]{he2025cameractrl}
Hao He, Yinghao Xu, Yuwei Guo, Gordon Wetzstein, Bo Dai, Hongsheng Li, and
  Ceyuan Yang.
\newblock Cameractrl: Enabling camera control for video diffusion models.
\newblock In \emph{ICLR}, 2025.

\bibitem[Ho and Salimans(2021)]{ho2022classifier}
Jonathan Ho and Tim Salimans.
\newblock Classifier-free diffusion guidance.
\newblock In \emph{NeurIPS Workshop}, 2021.

\bibitem[Ho et~al.(2020)Ho, Jain, and Abbeel]{ho2020denoising}
Jonathan Ho, Ajay Jain, and Pieter Abbeel.
\newblock Denoising diffusion probabilistic models.
\newblock In \emph{Neurips}, 2020.

\bibitem[Hu et~al.(2022)Hu, Shen, Wallis, Allen-Zhu, Li, Wang, Wang, Chen,
  et~al.]{hu2022lora}
Edward~J Hu, Yelong Shen, Phillip Wallis, Zeyuan Allen-Zhu, Yuanzhi Li, Shean
  Wang, Lu Wang, Weizhu Chen, et~al.
\newblock Lora: Low-rank adaptation of large language models.
\newblock \emph{ICLR}, 2022.

\bibitem[Hu(2024)]{hu2024animate}
Li Hu.
\newblock Animate anyone: Consistent and controllable image-to-video synthesis
  for character animation.
\newblock In \emph{CVPR}, 2024.

\bibitem[Huang et~al.(2024)Huang, He, Yu, Zhang, Si, Jiang, Zhang, Wu, Jin,
  Chanpaisit, et~al.]{huang2024vbench}
Ziqi Huang, Yinan He, Jiashuo Yu, Fan Zhang, Chenyang Si, Yuming Jiang, Yuanhan
  Zhang, Tianxing Wu, Qingyang Jin, Nattapol Chanpaisit, et~al.
\newblock Vbench: Comprehensive benchmark suite for video generative models.
\newblock In \emph{2024 IEEE/CVF Conference on Computer Vision and Pattern
  Recognition (CVPR)}, pages 21807--21818. IEEE, 2024.

\bibitem[Jin et~al.(2025)Jin, Dai, Luo, Baek, and Cho]{jin2025flovd}
Wonjoon Jin, Qi Dai, Chong Luo, Seung-Hwan Baek, and Sunghyun Cho.
\newblock Flovd: Optical flow meets video diffusion model for enhanced
  camera-controlled video synthesis.
\newblock In \emph{CVPR}, 2025.

\bibitem[Kingma and Welling(2014)]{kingma2013auto}
Diederik~P Kingma and Max Welling.
\newblock Auto-encoding variational bayes.
\newblock In \emph{ICLR}, 2014.

\bibitem[Kuang et~al.(2024)Kuang, Cai, He, Xu, Li, Guibas, and
  Wetzstein]{kuang2024collaborative}
Zhengfei Kuang, Shengqu Cai, Hao He, Yinghao Xu, Hongsheng Li, Leonidas~J
  Guibas, and Gordon Wetzstein.
\newblock Collaborative video diffusion: Consistent multi-video generation with
  camera control.
\newblock \emph{NeurIPS}, 2024.

\bibitem[Lipman et~al.(2023)Lipman, Chen, Ben-Hamu, Nickel, and
  Le]{lipman2022flow}
Yaron Lipman, Ricky~TQ Chen, Heli Ben-Hamu, Maximilian Nickel, and Matt Le.
\newblock Flow matching for generative modeling.
\newblock In \emph{ICLR}, 2023.

\bibitem[Liu et~al.(2023)Liu, Gong, and Liu]{liu2022flow}
Xingchao Liu, Chengyue Gong, and Qiang Liu.
\newblock Flow straight and fast: Learning to generate and transfer data with
  rectified flow.
\newblock In \emph{ICLR}, 2023.

\bibitem[Melas-Kyriazi et~al.(2024)Melas-Kyriazi, Laina, Rupprecht, Neverova,
  Vedaldi, Gafni, and Kokkinos]{melaskyriazi2024im3d}
Luke Melas-Kyriazi, Iro Laina, Christian Rupprecht, Natalia Neverova, Andrea
  Vedaldi, Oran Gafni, and Filippos Kokkinos.
\newblock Im-3d: Iterative multiview diffusion and reconstruction for
  high-quality 3d generation.
\newblock \emph{ICML}, 2024.

\bibitem[Oquab et~al.(2023)Oquab, Darcet, Moutakanni, Vo, Szafraniec, Khalidov,
  Fernandez, Haziza, Massa, El-Nouby, et~al.]{oquab2023dinov2}
Maxime Oquab, Timoth{\'e}e Darcet, Th{\'e}o Moutakanni, Huy Vo, Marc
  Szafraniec, Vasil Khalidov, Pierre Fernandez, Daniel Haziza, Francisco Massa,
  Alaaeldin El-Nouby, et~al.
\newblock Dinov2: Learning robust visual features without supervision.
\newblock \emph{arXiv preprint arXiv:2304.07193}, 2023.

\bibitem[Peebles and Xie(2023)]{peebles2023scalable}
William Peebles and Saining Xie.
\newblock Scalable diffusion models with transformers.
\newblock In \emph{ICCV}, 2023.

\bibitem[Polyak et~al.(2024)Polyak, Zohar, Brown, Tjandra, Sinha, Lee, Vyas,
  Shi, Ma, Chuang, et~al.]{polyak2024movie}
Adam Polyak, Amit Zohar, Andrew Brown, Andros Tjandra, Animesh Sinha, Ann Lee,
  Apoorv Vyas, Bowen Shi, Chih-Yao Ma, Ching-Yao Chuang, et~al.
\newblock Movie gen: A cast of media foundation models.
\newblock \emph{arXiv preprint arXiv:2410.13720}, 2024.

\bibitem[Radford et~al.(2021)Radford, Kim, Hallacy, Ramesh, Goh, Agarwal,
  Sastry, Askell, Mishkin, Clark, et~al.]{radford2021learning}
Alec Radford, Jong~Wook Kim, Chris Hallacy, Aditya Ramesh, Gabriel Goh,
  Sandhini Agarwal, Girish Sastry, Amanda Askell, Pamela Mishkin, Jack Clark,
  et~al.
\newblock Learning transferable visual models from natural language
  supervision.
\newblock In \emph{ICML}, 2021.

\bibitem[Raffel et~al.(2020)Raffel, Shazeer, Roberts, Lee, Narang, Matena,
  Zhou, Li, and Liu]{raffel2020exploring}
Colin Raffel, Noam Shazeer, Adam Roberts, Katherine Lee, Sharan Narang, Michael
  Matena, Yanqi Zhou, Wei Li, and Peter~J Liu.
\newblock Exploring the limits of transfer learning with a unified text-to-text
  transformer.
\newblock \emph{JMLR}, 2020.

\bibitem[Rombach et~al.(2022)Rombach, Blattmann, Lorenz, Esser, and
  Ommer]{rombach2022high}
Robin Rombach, Andreas Blattmann, Dominik Lorenz, Patrick Esser, and Bj{\"o}rn
  Ommer.
\newblock High-resolution image synthesis with latent diffusion models.
\newblock In \emph{CVPR}, 2022.

\bibitem[Ronneberger et~al.(2015)Ronneberger, Fischer, and
  Brox]{ronneberger2015u}
Olaf Ronneberger, Philipp Fischer, and Thomas Brox.
\newblock U-net: Convolutional networks for biomedical image segmentation.
\newblock In \emph{MICCAI}, 2015.

\bibitem[Schonberger and Frahm(2016)]{schonberger2016structure}
Johannes~L Schonberger and Jan-Michael Frahm.
\newblock Structure-from-motion revisited.
\newblock In \emph{CVPR}, 2016.

\bibitem[Sitzmann et~al.(2021)Sitzmann, Rezchikov, Freeman, Tenenbaum, and
  Durand]{sitzmann2021light}
Vincent Sitzmann, Semon Rezchikov, Bill Freeman, Josh Tenenbaum, and Fredo
  Durand.
\newblock Light field networks: Neural scene representations with
  single-evaluation rendering.
\newblock In \emph{NeurIPS}, 2021.

\bibitem[Sohl-Dickstein et~al.(2015)Sohl-Dickstein, Weiss, Maheswaranathan, and
  Ganguli]{sohl2015deep}
Jascha Sohl-Dickstein, Eric Weiss, Niru Maheswaranathan, and Surya Ganguli.
\newblock Deep unsupervised learning using nonequilibrium thermodynamics.
\newblock In \emph{ICML}, 2015.

\bibitem[Song et~al.(2021)Song, Sohl-Dickstein, Kingma, Kumar, Ermon, and
  Poole]{song2021score}
Yang Song, Jascha Sohl-Dickstein, Diederik~P Kingma, Abhishek Kumar, Stefano
  Ermon, and Ben Poole.
\newblock Score-based generative modeling through stochastic differential
  equations.
\newblock In \emph{ICLR}, 2021.

\bibitem[Teed and Deng(2020)]{teed2020raft}
Zachary Teed and Jia Deng.
\newblock Raft: Recurrent all-pairs field transforms for optical flow.
\newblock In \emph{European conference on computer vision}, pages 402--419.
  Springer, 2020.

\bibitem[Unterthiner et~al.(2018)Unterthiner, Van~Steenkiste, Kurach, Marinier,
  Michalski, and Gelly]{unterthiner2018towards}
Thomas Unterthiner, Sjoerd Van~Steenkiste, Karol Kurach, Raphael Marinier,
  Marcin Michalski, and Sylvain Gelly.
\newblock Towards accurate generative models of video: A new metric \&
  challenges.
\newblock \emph{arXiv preprint arXiv:1812.01717}, 2018.

\bibitem[Van~Hoorick et~al.(2024)Van~Hoorick, Wu, Ozguroglu, Sargent, Liu,
  Tokmakov, Dave, Zheng, and Vondrick]{van2024generative}
Basile Van~Hoorick, Rundi Wu, Ege Ozguroglu, Kyle Sargent, Ruoshi Liu, Pavel
  Tokmakov, Achal Dave, Changxi Zheng, and Carl Vondrick.
\newblock Generative camera dolly: Extreme monocular dynamic novel view
  synthesis.
\newblock In \emph{ECCV}, 2024.

\bibitem[Voleti et~al.(2024)Voleti, Yao, Boss, Letts, Pankratz, Tochilkin,
  Laforte, Rombach, and Jampani]{voleti2024sv3d}
Vikram Voleti, Chun-Han Yao, Mark Boss, Adam Letts, David Pankratz, Dmitry
  Tochilkin, Christian Laforte, Robin Rombach, and Varun Jampani.
\newblock Sv3d: Novel multi-view synthesis and 3d generation from a single
  image using latent video diffusion.
\newblock In \emph{ECCV}, 2024.

\bibitem[Wan et~al.(2025)Wan, Wang, Ai, Wen, Mao, Xie, Chen, Yu, Zhao, Yang,
  et~al.]{wan2025wan}
Team Wan, Ang Wang, Baole Ai, Bin Wen, Chaojie Mao, Chen-Wei Xie, Di Chen,
  Feiwu Yu, Haiming Zhao, Jianxiao Yang, et~al.
\newblock Wan: Open and advanced large-scale video generative models.
\newblock \emph{arXiv preprint arXiv:2503.20314}, 2025.

\bibitem[Wang et~al.(2024{\natexlab{a}})Wang, Wu, Huang, Shi, Shen, Song, Liu,
  and Li]{wang2024your}
Fu-Yun Wang, Xiaoshi Wu, Zhaoyang Huang, Xiaoyu Shi, Dazhong Shen, Guanglu
  Song, Yu Liu, and Hongsheng Li.
\newblock Be-your-outpainter: Mastering video outpainting through
  input-specific adaptation.
\newblock In \emph{ECCV}, 2024{\natexlab{a}}.

\bibitem[Wang et~al.(2025)Wang, Ma, Liu, Hou, Xu, Wang, Juefei-Xu, Luo, Zhang,
  Hou, et~al.]{wang2025lingen}
Hongjie Wang, Chih-Yao Ma, Yen-Cheng Liu, Ji Hou, Tao Xu, Jialiang Wang, Felix
  Juefei-Xu, Yaqiao Luo, Peizhao Zhang, Tingbo Hou, et~al.
\newblock Lingen: Towards high-resolution minute-length text-to-video
  generation with linear computational complexity.
\newblock In \emph{CVPR}, 2025.

\bibitem[Wang et~al.(2024{\natexlab{b}})Wang, Yuan, Wang, Li, Chen, Xia, Luo,
  and Shan]{wang2024motionctrl}
Zhouxia Wang, Ziyang Yuan, Xintao Wang, Yaowei Li, Tianshui Chen, Menghan Xia,
  Ping Luo, and Ying Shan.
\newblock Motionctrl: A unified and flexible motion controller for video
  generation.
\newblock In \emph{ACM SIGGRAPH 2024 Conference Papers}, pages 1--11,
  2024{\natexlab{b}}.

\bibitem[Wu et~al.(2025)Wu, Gao, Poole, Trevithick, Zheng, Barron, and
  Holynski]{wu2025cat4d}
Rundi Wu, Ruiqi Gao, Ben Poole, Alex Trevithick, Changxi Zheng, Jonathan~T
  Barron, and Aleksander Holynski.
\newblock Cat4d: Create anything in 4d with multi-view video diffusion models.
\newblock In \emph{CVPR}, 2025.

\bibitem[Xiao et~al.(2025)Xiao, Ouyang, Zhou, Yang, Yang, Si, and
  Pan]{xiao2025trajectory}
Zeqi Xiao, Wenqi Ouyang, Yifan Zhou, Shuai Yang, Lei Yang, Jianlou Si, and
  Xingang Pan.
\newblock Trajectory attention for fine-grained video motion control.
\newblock In \emph{ICLR}, 2025.

\bibitem[Xu et~al.(2024)Xu, Nie, Liu, Liu, Kautz, Wang, and
  Vahdat]{xu2024camco}
Dejia Xu, Weili Nie, Chao Liu, Sifei Liu, Jan Kautz, Zhangyang Wang, and Arash
  Vahdat.
\newblock Camco: Camera-controllable 3d-consistent image-to-video generation.
\newblock \emph{arXiv preprint arXiv:2406.02509}, 2024.

\bibitem[Yang et~al.(2025)Yang, Teng, Zheng, Ding, Huang, Xu, Yang, Hong,
  Zhang, Feng, Yin, Yuxuan.Zhang, Wang, Cheng, Xu, Gu, Dong, and
  Tang]{yang2025cogvideox}
Zhuoyi Yang, Jiayan Teng, Wendi Zheng, Ming Ding, Shiyu Huang, Jiazheng Xu,
  Yuanming Yang, Wenyi Hong, Xiaohan Zhang, Guanyu Feng, Da Yin, Yuxuan.Zhang,
  Weihan Wang, Yean Cheng, Bin Xu, Xiaotao Gu, Yuxiao Dong, and Jie Tang.
\newblock Cogvideox: Text-to-video diffusion models with an expert transformer.
\newblock In \emph{ICLR}, 2025.

\bibitem[Yin et~al.(2023)Yin, Wu, Liang, Shi, Li, Ming, and
  Duan]{yin2023dragnuwa}
Shengming Yin, Chenfei Wu, Jian Liang, Jie Shi, Houqiang Li, Gong Ming, and Nan
  Duan.
\newblock Dragnuwa: Fine-grained control in video generation by integrating
  text, image, and trajectory.
\newblock \emph{arXiv preprint arXiv:2308.08089}, 2023.

\bibitem[Yin et~al.(2025)Yin, Zhang, Zhang, Freeman, Durand, Shechtman, and
  Huang]{yin2025causvid}
Tianwei Yin, Qiang Zhang, Richard Zhang, William~T Freeman, Fredo Durand, Eli
  Shechtman, and Xun Huang.
\newblock From slow bidirectional to fast autoregressive video diffusion
  models.
\newblock In \emph{CVPR}, 2025.

\bibitem[Zhang et~al.(2025)Zhang, Paiss, Zada, Karnad, Jacobs, Pritch, Mosseri,
  Shou, Wadhwa, and Ruiz]{zhang2025recapture}
David~Junhao Zhang, Roni Paiss, Shiran Zada, Nikhil Karnad, David~E Jacobs,
  Yael Pritch, Inbar Mosseri, Mike~Zheng Shou, Neal Wadhwa, and Nataniel Ruiz.
\newblock Recapture: Generative video camera controls for user-provided videos
  using masked video fine-tuning.
\newblock In \emph{CVPR}, 2025.

\bibitem[Zhang et~al.(2023)Zhang, Rao, and Agrawala]{zhang2023adding}
Lvmin Zhang, Anyi Rao, and Maneesh Agrawala.
\newblock Adding conditional control to text-to-image diffusion models.
\newblock In \emph{ICCV}, 2023.

\bibitem[Zuo et~al.(2024)Zuo, Gu, Qiu, Dong, Yuan, Peng, Zhu, Bo, Dong, Huang,
  et~al.]{zuo2024videomv}
Qi Zuo, Xiaodong Gu, Lingteng Qiu, Yuan Dong, Weihao Yuan, Rui Peng, Siyu Zhu,
  Liefeng Bo, Zilong Dong, Qixing Huang, et~al.
\newblock Videomv: Consistent multi-view generation based on large video
  generative model.
\newblock 2024.

\end{thebibliography}
}

\setcounter{topnumber}{3}
\setcounter{dbltopnumber}{3}
\setcounter{bottomnumber}{2}
\setcounter{totalnumber}{5}
\renewcommand{\topfraction}{0.9}
\renewcommand{\dbltopfraction}{0.9}
\renewcommand{\bottomfraction}{0.5}
\renewcommand{\textfraction}{0.07}
\renewcommand{\floatpagefraction}{0.7}
\renewcommand{\dblfloatpagefraction}{0.7}

\clearpage
\setcounter{page}{1}
\maketitlesupplementary

\setcounter{section}{0}
\renewcommand{\thesection}{A\arabic{section}}
\renewcommand{\theHsection}{A\arabic{section}}
\setcounter{figure}{0}
\renewcommand{\thefigure}{A\arabic{figure}}
\renewcommand{\theHfigure}{A\arabic{figure}}
\setcounter{table}{0}
\renewcommand{\thetable}{A\arabic{table}}
\renewcommand{\theHtable}{A\arabic{table}}

\section{Implementation Details}
\label{sec:supp_trainingdetails}
\subsection{Base Model}
\begin{figure*}[t]
    \centering
    \includegraphics[width=\textwidth]{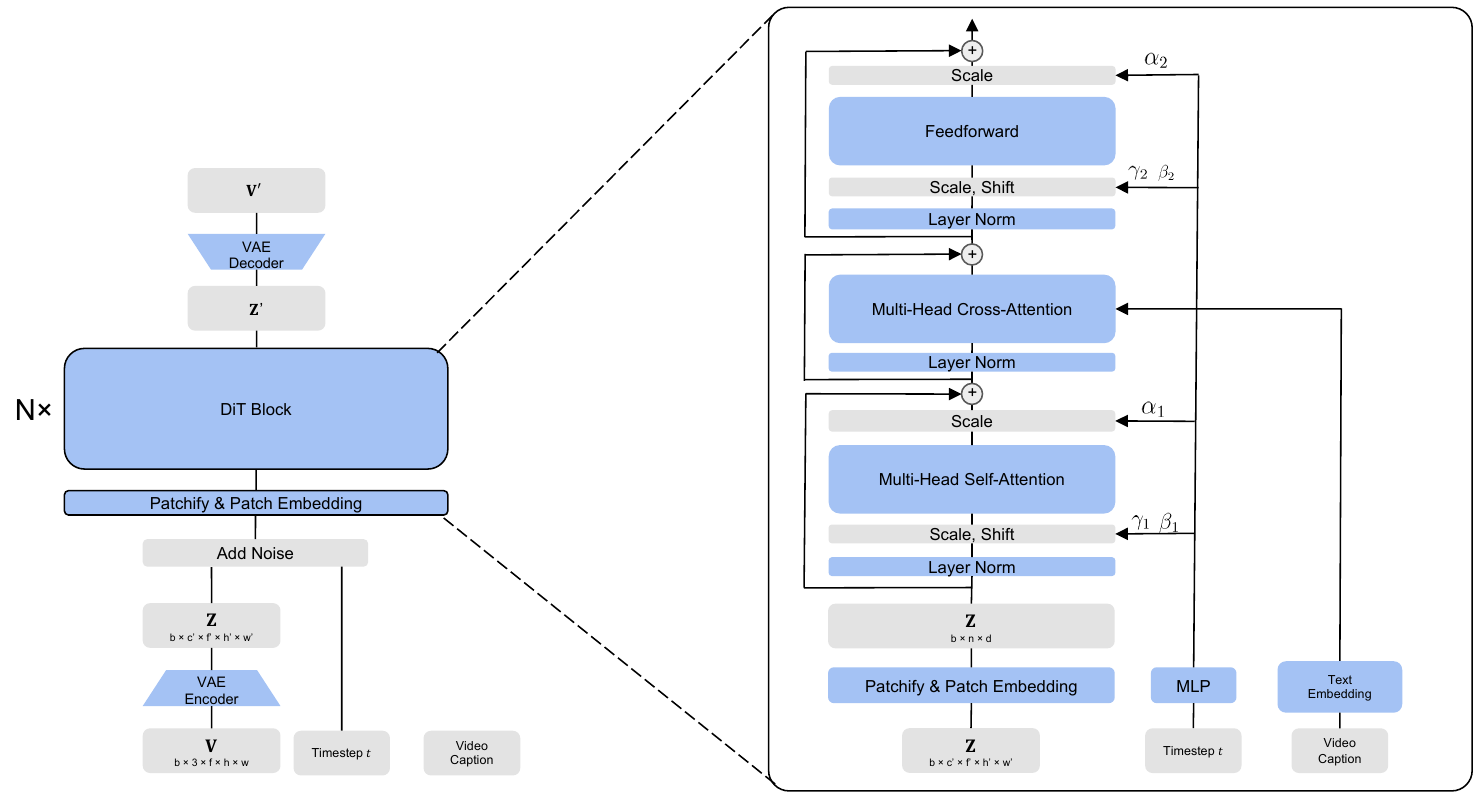}
    \caption{\textbf{Overview of the base Wan2.1 T2V model.}}
    \label{fig:sup_base_architecture}
\end{figure*}

We use the open-source Wan2.1-T2V-1.3B model \citep{wan2025wan} as the base text-to-video diffusion model for fine-tuning. The architecture of the base model is illustrated in Fig.~\ref{fig:sup_base_architecture}. Here we briefly summarize its design, which follows the Diffusion Transformer (DiT) paradigm \citep{peebles2023scalable}. Given a training video $\mathbf{V}$, a VAE encoder first maps it to the latent space as $\mathbf{Z}$. Noise is then added to $\mathbf{Z}$ according to a sampled diffusion timestep $t$, and the transformer is trained to predict the injected noise.

As in standard DiT, the noised latent $\mathbf{Z}$ is patchified, and each patch is embedded into a token, producing a sequence of video tokens. This sequence is passed through a stack of transformer blocks. In each block of Wan2.1, the video tokens first undergo full self-attention, followed by cross-attention with the text caption to enable text conditioning. A feedforward network then processes the attended tokens, and the timestep $t$ is injected via adaLN-Zero, as in standard DiT. After all transformer blocks, the tokens are unpatchified into a predicted latent noise $\mathbf{Z}'$, which is then decoded by the VAE decoder into $\mathbf{V}'$ for computing the loss against the ground-truth noise.

A key distinction between Wan2.1 and some other open-source video generation models is its attention design: Wan2.1 employs a single full self-attention module per transformer block, rather than separating spatial attention (within frames) and temporal attention (across frames). \ourmodel inherits this property. Specifically, we operate on the frame-concatenated sequence of tokens of both source and noised target videos, allowing the model to capture inter-frame dependencies through global attention. This design is demonstrated in \citep{bai2025recammaster} to be important for video-to-video generation as it enables coherent spatial reasoning and consistent scene structure across frames.

\subsection{Training Details}
We implement \ourmodel using the DiffSynth-Studio library \citep{duan2024diffsynth}, built on PyTorch Lightning \citep{Falcon_PyTorch_Lightning_2019}. Consistent with the base Wan2.1-T2V-1.3B model, \ourmodel generates videos of 81 frames at a resolution of $832 \times 480$. Both the source and target videos follow this length and resolution. The model architecture is illustrated in Fig.~\ref{fig:model_architecture}, where trainable components are highlighted in red and frozen parameters are shown in blue. We use a learning rate of 1e-4 and a batch size of 1. Training is performed for 20 epochs with 1000 steps per epoch, taking roughly 3.5 days on eight Nvidia H100 GPUs.

\section{LLM Rewriter Robustness Analysis} 
\label{sec:supp_rewriter_robustness}
We use \texttt{Gemini-2.5-Flash} as the backbone model for our LLM rewriters. To evaluate the robustness and reliability of our rewriter, we conduct two additional studies: (1) translating natural language camera prompts into 6-DoF camera extrinsic parameter trajectories, and (2) translating camera prompts into $S=4$ dense prompts for dense camera prompt conditioning.

\begin{figure}[h]
  \centering
  \includegraphics[width=\linewidth]{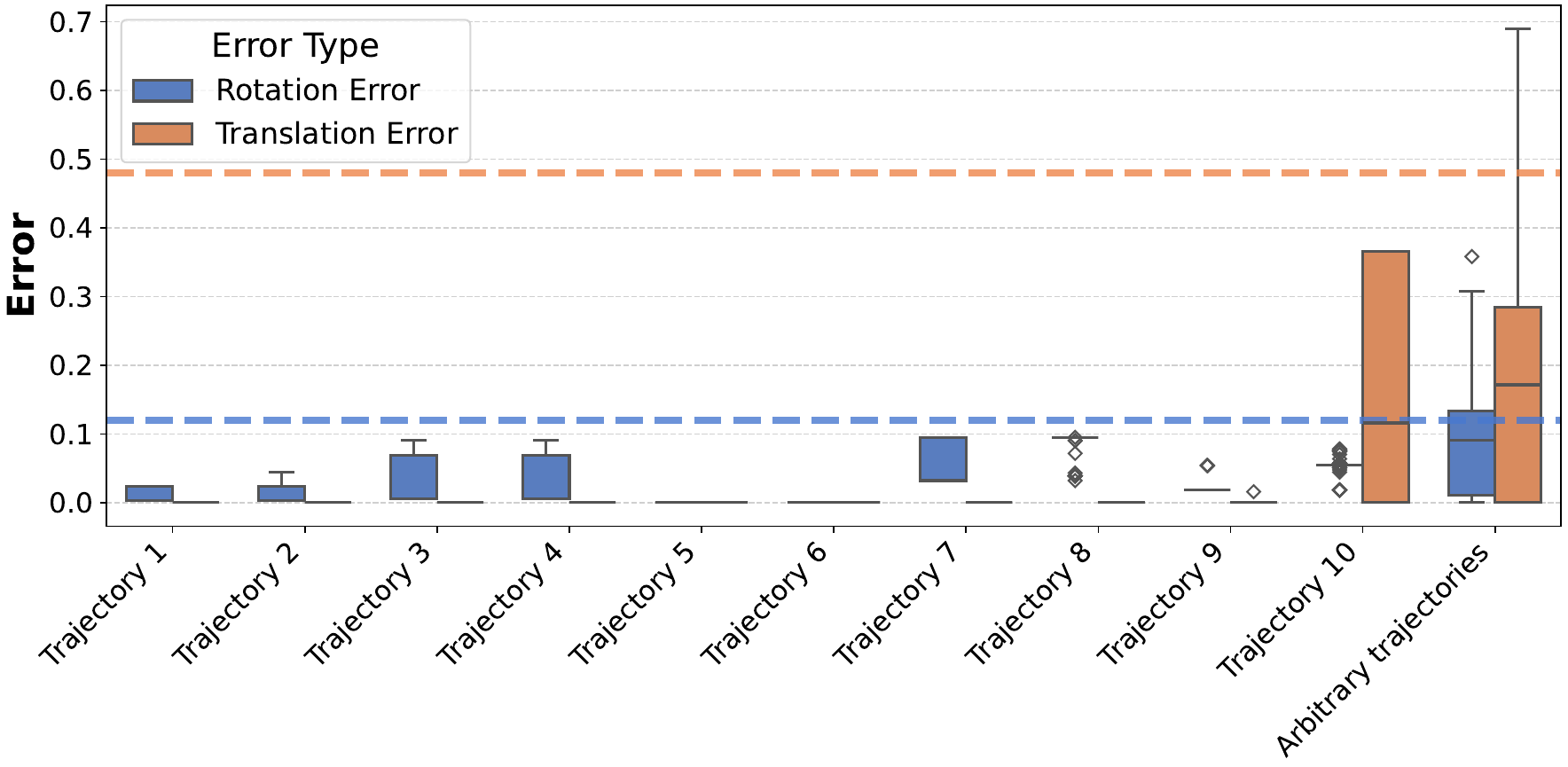}
  \caption{\textbf{LLM rewriting error for translating camera prompts of basic and arbitrary trajectories into 6-DoF camera extrinsics.} Blue and orange lines indicate the rotation and translation error achieved by the best competing SOTA method, respectively.}
  \label{fig:LLM_error}
\end{figure}

\revise{Fig.~\ref{fig:LLM_error} characterizes the stability of the rewriter when it maps a text instruction to a camera extrinsics trajectory. Each input is evaluated over $100$ independent runs, and the resulting rotation and translation errors are summarized as box plots. Two families of input are considered: the $10$ predefined basic camera trajectories, and a set of $100$ arbitrary complex motions, for each of which the rewriter's predicted extrinsics are compared against the ground truth. The blue and orange horizontal lines mark the rotation and translation error of the strongest existing baseline (Table~\ref{table:baseline} in the main text).}

Across all evaluated trajectory types, our rewriter consistently achieves low reconstruction error with small variance across repeated runs, demonstrating strong robustness and stability. In particular, the generated trajectories remain substantially more accurate than the strongest baseline even for highly complex arbitrary camera motions. 

For translating camera prompts into $S=4$ dense prompts, since it is difficult to conduct a quantitative study, we empirically conduct a human evaluation and confirm its accuracy. These results indicate that the LLM rewriter can reliably infer both the geometric structure and motion semantics encoded in natural language camera descriptions.

\subsection{\revise{Expanded Rewriter Benchmark on Complex Trajectories}}
\revise{We additionally assess rewriter reliability (Sec.~\ref{subsec:rewriter_reliability}) on a benchmark of $280$ prompts spanning five categories: canonical presets (C1), paraphrases (C2), compound multi-phase instructions (C3), vague instructions (C4), and non-motion cinematography jargon (C5). Each prompt is evaluated with \texttt{gemini-2.5-flash} over $n{=}5$ independent samples at temperature $\tau{=}1.0$. A parse is counted as valid only when all six output lines are present and each line contains exactly one number per latent frame. Direction accuracy requires the net sign of every degree of freedom to match the ground truth, with less than $20\%$ of the motion leaking into unintended axes, and self-consistency is the mean pairwise error across the five repeats. The main results appear in Tab.~\ref{tab:rewriter_main}; Tab.~\ref{tab:rewriter_temp} and Tab.~\ref{tab:rewriter_model} vary the sampling temperature and the rewriter model, and Tab.~\ref{tab:rewriter_retry} shows that a single retry removes the remaining parse failures.}

\revise{Two failure modes are notable. The first concerns vague prompts (C4), which admit no single correct trajectory and whose self-consistency is roughly ten times worse than that of the other categories. The second concerns non-motion cinematography jargon (C5), such as \textit{``rack focus''}, for which the rewriter frequently synthesizes spurious camera motion rather than returning a static trajectory; for \texttt{gemini-2.5-flash} this occurs in approximately $60\%$ of cases. Compound prompts (C3) require a separate qualification: their trajectory errors are measured against an analytic ground truth that adopts a fixed magnitude convention, so part of the reported C3 error reflects a mismatch in convention rather than a genuine error, and the appropriate metrics for C3 are direction accuracy and self-consistency.}

\begin{table*}[t]\centering\small
\caption{\revise{\textbf{Rewriter robustness by prompt category, for \texttt{gemini-2.5-flash} at temperature $\tau{=}1.0$ with $n{=}5$ samples per prompt.} ParseFail is the fraction of outputs that cannot be parsed into a valid parameter array. FmtViol is the fraction of valid parses that violate the stated smoothness, normalization, or zero-start rules. TransErr and RotErr are measured against the ground truth, and lower is better. DirAcc is the fraction of cases where the net sign of every degree of freedom is correct and less than $20\%$ of the motion leaks into unintended axes. SelfCons is the mean pairwise error across the $5$ repeats, where lower means more deterministic. Categories C4 (vague) and C5 (jargon) have no analytic ground truth, so TransErr and RotErr are omitted for them.}}
\label{tab:rewriter_main}
\begin{tabular}{lrrrrrrr}
\toprule
Category & $N$ & ParseFail & FmtViol & TransErr & RotErr & DirAcc & SelfCons(TransErr/RotErr) \\
\midrule
C1 Canonical & 50 & 0.0\% & 0.0\% & 0.0002 & 0.48 & 100.0\% & 0.0004/0.30 \\
C2 Paraphrase & 500 & 0.0\% & 1.2\% & 0.0303 & 1.25 & 98.2\% & 0.0282/1.23 \\
C3 Compound & 500 & 0.2\% & 1.8\% & 0.0372 & 1.61 & 98.8\% & 0.0486/1.91 \\
C4 Vague & 200 & 2.0\% & 24.5\% & -- & -- & -- & -- \\
C5 Jargon & 150 & 2.0\% & 2.0\% & -- & -- & 84.7\% & -- \\
\bottomrule
\end{tabular}
\end{table*}

\begin{table}[t]\centering\small
\caption{\textbf{Effect of the sampling temperature on the C1 and C3 subset, for \texttt{gemini-2.5-flash} with $n{=}5$ samples per prompt.}}
\label{tab:rewriter_temp}
\begin{tabular}{lrrrr}
\toprule
$\tau$ & ParseFail & TransErr & RotErr & DirAcc \\
\midrule
0.0 & 0.0\% & 0.0174 & 1.51 & 100.0\% \\
0.5 & 0.0\% & 0.0268 & 1.48 & 100.0\% \\
1.0 & 0.0\% & 0.0282 & 1.50 & 100.0\% \\
\bottomrule
\end{tabular}
\end{table}

\begin{table}[t]\centering\small
\caption{\textbf{Effect of the rewriter model on the C1, C3, and C5 subsets, at temperature $1.0$ with $n{=}5$ samples per prompt.} The pipeline is not tied to a single model. ``C5 halluc'' is the rate at which non-motion cinematography jargon is turned into spurious camera motion.}
\label{tab:rewriter_model}
\resizebox{\columnwidth}{!}{%
\begin{tabular}{lrrrrr}
\toprule
Model & ParseFail & TransErr & RotErr & DirAcc & C5 halluc \\
\midrule
flash & 0.6\% & 0.0338 & 1.50 & 96.1\% & 60.0\% \\
pro & 0.3\% & 0.0300 & 1.50 & 95.9\% & 90.0\% \\
flash-lite & 0.0\% & 0.3481 & 2.63 & 74.1\% & 40.0\% \\
\bottomrule
\end{tabular}}
\end{table}

\begin{table}[t]\centering\small
\caption{\textbf{Effect of retrying after a parse failure, for \texttt{gemini-2.5-flash} at temperature $\tau{=}1.0$.} We report the per-call failure rate and the expected failure rate after up to $k$ independent retries, assuming the retries are independent. The last column shows the empirical rate of at least one success in $5$ samples.}
\label{tab:rewriter_retry}
\resizebox{\columnwidth}{!}{%
\begin{tabular}{lrrrrr}
\toprule
Cat & per-call fail & $k{=}1$ & $k{=}2$ & $k{=}3$ & emp. $\ge1$/5 ok \\
\midrule
C1 & 0.0\% & 0.0\% & 0.0\% & 0.0\% & 100.0\% \\
C2 & 0.0\% & 0.0\% & 0.0\% & 0.0\% & 100.0\% \\
C3 & 0.2\% & 0.2\% & 0.0\% & 0.0\% & 100.0\% \\
C4 & 2.0\% & 2.0\% & 0.0\% & 0.0\% & 100.0\% \\
C5 & 2.0\% & 2.0\% & 0.0\% & 0.0\% & 100.0\% \\
\bottomrule
\end{tabular}}
\end{table}

\subsection{\revise{Rewriter Latency and Authoring Burden}}
\revise{Tab.~\ref{tab:rewriter_latency} reports the per-call latency and cost of the rewriter, measured under concurrent batch load. The output token counts include the billed ``thinking'' tokens. Tab.~\ref{tab:authoring_burden} compares how many values a user must supply to specify a camera trajectory under each method.}

\begin{table}[t]\centering\small
\caption{\textbf{Rewriter latency and cost per call, measured under concurrent batch load.} The output token counts include the ``thinking'' tokens, which are billed as output.}
\label{tab:rewriter_latency}
\resizebox{\columnwidth}{!}{%
\begin{tabular}{lrrrrrr}
\toprule
Model & $N$ & p50 & p90 & p95 & in/out tok & \$/call \\
 & & (s) & (s) & (s) & (mean) & \\
\midrule
flash & 1800 & 13.6 & 36.9 & 43.7 & 5469/3818 & \$0.00311 \\
pro & 700 & 27.6 & 79.8 & 92.9 & 5468/4912 & \$0.05595 \\
flash-lite & 700 & 2.2 & 3.4 & 8.9 & 5468/833 & \$0.00088 \\
\bottomrule
\end{tabular}}
\end{table}

\begin{table*}[t]\centering\small
\caption{\textbf{How many values a user must supply to specify the desired camera motion for an $81$-frame clip.} \ourmodel needs a single sentence, which the rewriter then expands into the internal control signals.}
\label{tab:authoring_burden}
\begin{tabular}{lll}
\toprule
Method & User must supply & Count ($81$ frames) \\
\midrule
\recammaster & per-frame $4{\times}4$ extrinsic & $81{\times}16{=}1296$ ($81{\times}12{=}972$ non-trivial) \\
\gcdolly & relative camera pose (azimuth, elevation, distance) & $\sim$3 scalars (orbit-restricted) \\
\das & per-frame poses \emph{plus} a rendered 3D tracking video & per-frame poses $+$ depth$+$track preprocessing \\
\textbf{\ourmodel} & one natural-language sentence & \textbf{1 sentence} \\
\bottomrule
\end{tabular}
\end{table*}

\section{\revise{Coordinate and Normalization Conventions}}
\label{sec:supp_conventions}
\revise{This section documents the full coordinate and normalization conventions underlying the 6-DoF camera representation summarized in Sec.~\ref{subsec:6dof_camera_extrinsics_conditioning}.}

\paragraph{\revise{Relative conditioning}} \revise{The conditioning poses are \emph{relative}. For target frame $i$ we express the camera-to-world pose of the target camera in the coordinate frame of the source camera at frame $0$. The trajectory is therefore always defined relative to the source view, which is why the user never has to reason about a global world origin.}

\paragraph{\revise{6-DoF parameterization}} \revise{Each pose is stored as a 6-DoF vector $[x, y, z, \mathrm{roll}, \mathrm{pitch}, \mathrm{yaw}]$. We obtain the three rotation angles with \texttt{scipy}'s \texttt{Rotation.from\_matrix(}$\cdot$\texttt{).as\_euler('zxy', degrees=True)} and store them as $[\mathrm{roll}(z), \mathrm{pitch}(x), \mathrm{yaw}(y)]$ in degrees. We use the \texttt{zxy} Euler convention throughout. Matching this convention exactly matters when the rotation matrices are reconstructed from the stored angles.}

\paragraph{\revise{Normalization}} \revise{The rewriter normalizes the largest positional component of a trajectory to $1$. At inference we divide the three angles by $50.0$ before they enter the model and leave the translations unscaled so that tranlations and angels are on the same scale. For the alignment loss target (Sec.~\ref{subsec:text_camera_alignment}) we additionally divide the translation by $100$ for training stability. We sub-sample the $81$ video frames at every fourth frame, which yields the $21$ conditioning timesteps.}

\section{\revise{Failure Case Rubric and Automatic Detector}}
\label{sec:supp_failure_rubric}

\revise{
The \#Failures metric reported in Tab.~\ref{table:ablation} measures the number of generated clips with a severe failure.
We consider three broad types of failure: (1) severe visual artifacts that compromise the generated
scene or subject; (2) clear violations of the requested camera motion, such as motion in the wrong
direction or failure to execute the requested motion; and (3) substantial loss of source content,
including the scene, primary subject, or source dynamics. Minor imperfections such as slight
softness, small localized distortions, or mild background wobble are not counted as failures.

\paragraph{Failure categories.}
For consistent annotation, we further divide severe failures into six categories:
(F1) \emph{scene collapse}, where the scene structure disintegrates, melts, or smears and loses
geometric coherence;
(F2) \emph{scene-identity loss}, where the primary subject or scene changes identity, or substantial
hallucinated content replaces the source;
(F3) \emph{temporal breakdown}, characterized by severe frame-to-frame discontinuities such as
strobing, flickering, teleportation, or duplicated content;
(F4) \emph{camera violation}, where the generated camera motion is substantially inconsistent with
the instruction, such as remaining nearly static when a large motion is requested or moving clearly
in the wrong direction;
(F5) \emph{severe artifacts}, including persistent local defects such as duplicated or distorted
limbs and faces, extra people, or severe texture corruption while the overall scene remains
recognizable; and
(F6) \emph{degenerate output}, including frozen or near-duplicate frames throughout the clip, blank
frames, or substantially truncated output.
A clip is labeled as a failure if it clearly satisfies any of these criteria. When multiple criteria
apply, the annotator assigns the single dominant category; the six categories are then collapsed into
a binary success/failure label for the reported failure counts.
}

\paragraph{\revise{Automatic detector.}}
\revise{
We additionally use an automatic detector to assess whether the observed trends depend on manual
annotation. The detector combines a multimodal video judge with a deterministic check for degenerate
outputs. First, Gemini-2.5-Pro directly evaluates each generated video according to the rubric above.
Given the raw video clip, the judge returns a failure flag, a failure category, a severity score from
$0$ to $3$, and a brief explanation, using deterministic decoding
(\texttt{temperature}${=}0$). The severity levels correspond to \emph{0: no failure},
\emph{1: minor imperfection}, \emph{2: noticeable but non-critical failure}, and
\emph{3: severe failure}. We report both the number of clips with any detected failure
(severity $\geq 1$) and the number with severe failures (severity $=3$) in
Tab.~\ref{tab:e6_detector}. Because camera-motion compliance is evaluated separately, camera
violations (F4) are excluded from these automatic failure counts.

Second, we supplement the video judge with deterministic checks for degenerate outputs (F6).
A clip is flagged as frozen when the mean absolute difference between consecutive frames falls below
a fixed threshold $\tau_{\mathrm{frozen}}$, and as blank when its mean luminance falls below
$\tau_{\mathrm{black}}$. A clip is automatically flagged as a failure if either the video judge
detects a failure at the corresponding severity threshold or the deterministic detector identifies
a degenerate output.
}

\paragraph{\revise{Agreement with human evaluation.}}
\revise{
Tab.~\ref{tab:e6_detector} compares automatic and human failure counts across the six ablation
variants. Although the automatic detector produces systematically higher absolute counts, the two
evaluation protocols show similar trends across variants (Spearman $\rho{=}0.83$). The higher
automatic failure counts likely reflect the detector's greater sensitivity to localized or transient
artifacts that human annotators may not consider severe enough to reject the clip. In particular,
both identify CamPrompt (the full model) as having the fewest failures. We therefore use the human
annotations for the failure rates reported in the main results, while the automatic evaluation
provides an independent check that the relative trend is not specific to the manual annotation
procedure.
}

\paragraph{\revise{Statistical significance of the ablation.}}
\revise{
We further compare CamPrompt with the 6-DoF-only variant on identical source clips.
Their conventional visual quality metrics are statistically indistinguishable
(Tab.~\ref{tab:e6_sig}): none of the paired differences in CLIP-V, CLIP-T, or CLIP-F is significant
($p{=}0.93$, $0.16$, and $0.70$, respectively). FVD is also reported for these $N{=}250$ clips as a
point estimate, but its absolute value depends strongly on sample size and should not be compared
directly with the FVD reported on the full $N{=}1000$ test set.

The human-evaluated failure rate, in contrast, shows a clear difference
(Tab.~\ref{tab:e6_failrate}). CamPrompt reduces the failure rate from $10.8\%$ for the
6-DoF-only variant to $6.0\%$, a difference of $4.8$ percentage points
(95\% CI: $[2.4, 7.2]$; Fisher's exact test $p{=}1.4\times10^{-4}$).
Thus, while the two variants have comparable aggregate visual quality, the additional components
of CamPrompt substantially reduce the incidence of severe generation failures.
}

\begin{table*}[t]\centering\small
\caption{\revise{\textbf{Visual quality comparison between the full model and the 6-DoF-only variant on the same 250 source videos.} We report 95\% bootstrap confidence intervals for the paired differences in CLIP metrics and paired \(t\)-test \(p\)-values. None of the CLIP differences is statistically significant. FVD is reported as a point estimate; because FVD depends strongly on sample size, the values computed on these 250 videos should not be compared directly with the FVD reported on the full 1,000-video test set.}}
\label{tab:e6_sig}
\begin{tabular}{lrrrrl}\toprule
Metric & Full & 6-DoF only & Difference & 95\% CI & $p$-value \\ \midrule
CLIP-V & 97.11 & 97.12 & $-0.011$ & $[-0.24,+0.23]$ & 0.933 \\
CLIP-T & 26.67 & 26.73 & $-0.058$ & $[-0.14,+0.03]$ & 0.156 \\
CLIP-F & 99.54 & 99.54 & $+0.006$ & $[-0.02,+0.04]$ & 0.701 \\
FVD  & 176.2 & 183.6 & $-7.4$ & -- & -- \\
\bottomrule\end{tabular}
\end{table*}

\begin{table*}[t]\centering\small
\caption{\revise{\textbf{Generation failure rates from human evaluation (\(N=1000\) videos per variant).} Confidence intervals are 95\% Wilson intervals. The full model reduces the failure rate from 10.8\% for the 6-DoF-only variant to 6.0\% (difference: 4.8 percentage points, 95\% CI: [2.4, 7.2]; Fisher's exact \(p=1.4\times10^{-4}\))..}}
\label{tab:e6_failrate}
\begin{tabular}{lrl}\toprule Model variant & Failures & Failure rate (95\% CI) \\ \midrule
Camera prompt only             & 143 & 14.3\% [12.3, 16.6] \\
Camera prompt + Camera extrinsics            &  81 &  8.1\% [6.6, 10.0] \\
6-DoF camera extrinsics only                   & 108 & 10.8\% [9.0, 12.9] \\
Camera prompt + Camera extrinsics + Relative regression          &  74 &  7.4\% [5.9, 9.2] \\
Camera prompt + Camera extrinsics + Relative classification      &  75 &  7.5\% [6.0, 9.3] \\
\textbf{Camera prompt + Camera extrinsics + Absolute regression (Full model)}   &  60 &  6.0\% [4.7, 7.6] \\
\bottomrule\end{tabular}
\end{table*}

\begin{table*}[t]\centering\small
\caption{\revise{\textbf{Comparison of human and automatic failure detection.} Each model variant is evaluated on the same $N{=}1000$ generated videos.
Automatic failures are detected by Gemini-2.5-Pro from the generated video. Human and automatic failure counts show consistent trends across model variants (Spearman $\rho{=}0.83$). The \ourmodel full model is the row with the fewest failures under both counting methods. We report the human evaluation counts in
Tab.~\ref{table:ablation}.}}
\label{tab:e6_detector}
\begin{tabular}{lrrr}\toprule
Model variant & Manual & Auto (sev$\geq$3) & Auto (any) \\ \midrule
Camera prompt only & 143 & 186 & 214 \\
Camera prompt + Camera extrinsics & 81 & 162 & 178 \\
6-DoF camera extrinsics only & 108 & 139 & 167 \\
Camera prompt + Camera extrinsics + Relative regression & 74 & 125 & 147 \\
Camera prompt + Camera extrinsics + Relative classification & 75 & 152 & 178 \\
\textbf{Camera prompt + Camera extrinsics + Absolute regression (Full model)} & 60 & 108 & 127 \\
\bottomrule\end{tabular}
\end{table*}

\section{Details of Training Data}
\label{sec:supp_trainingdata}
We train our model on the multi-view video dataset from \recammaster \citep{bai2025recammaster}. This is a simulated dataset rendered in Unreal Engine 5 with diverse 3D environments, characters, and motions. Different 3D environments, characters, and motions are combined together to create a variety of dynamic scenes, where each dynamic scene consists of a unique 3D environment, character, and a specific motion of the character. For each dynamic scene, 10 videos with different random camera trajectories are rendered, creating a total of 136K videos from 13.6K dynamic scenes with 122K different camera trajectories. Fig.~\ref{fig:sup_dataset_demo} shows an example dynamic scene with 10 different camera trajectories. During training, one pair of videos from the same dynamic scene with different camera trajectories are sampled to use as source and target videos. For more details of the dataset, including the detailed rendering setup and parameters, we refer to \citet{bai2025recammaster}.

\begin{figure*}[t]
    \centering
    \includegraphics[width=\textwidth]{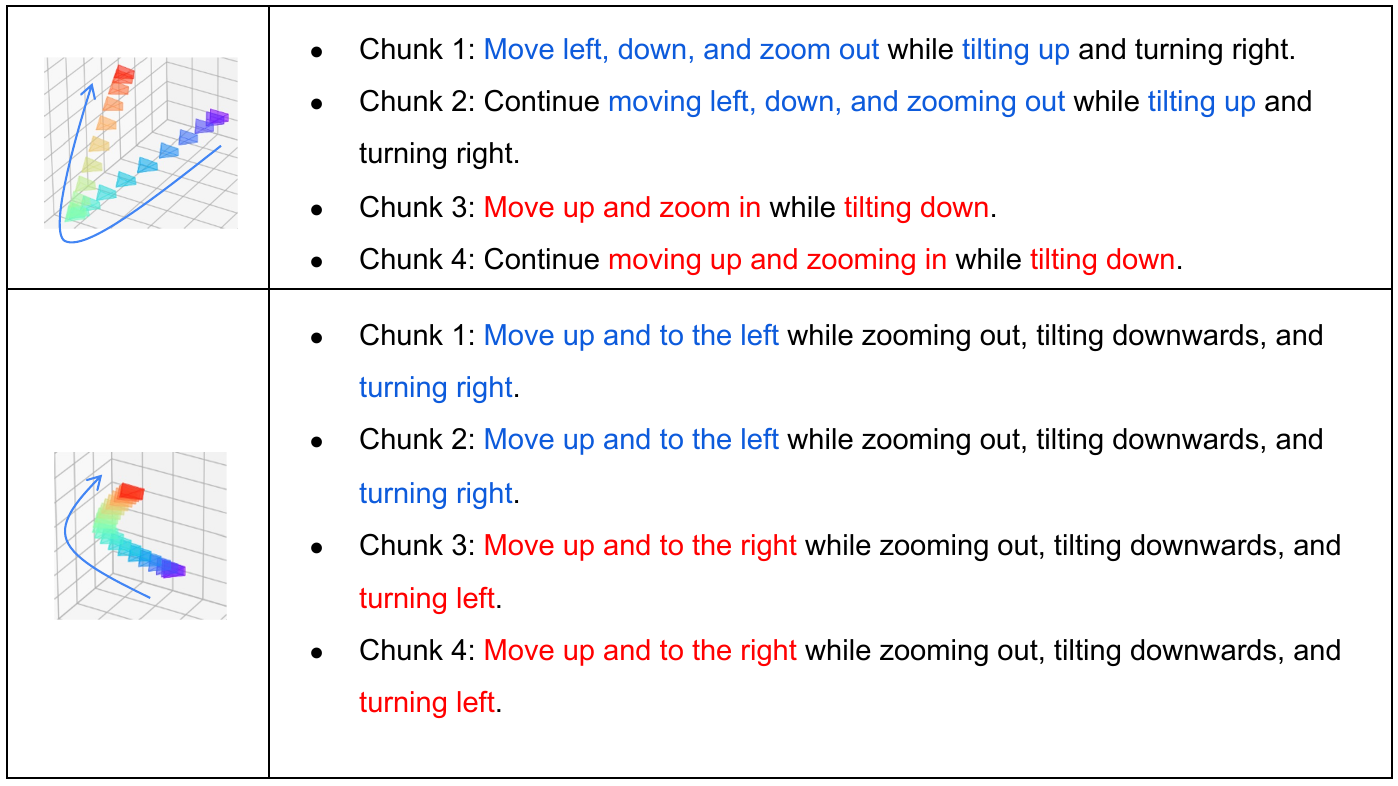}
    \caption{\textbf{Dense camera prompts in training set.} Two example trajectories in training data. An LLM is used to label each trajectory with dense camera prompts for training. Note the difference between the camera prompts of each chunk.}
    \label{fig:sup_trainingprompt_demo}
\end{figure*}

\recammaster labels each camera trajectory as a sequence of $4 \times 4$ homogeneous transformation matrices of the camera poses, while training our model requires a sequence of 6-DoF camera poses, with 6 numbers for each frame, and 4 dense camera prompts for each video. To this end, we use \texttt{scipy.spatial.transform.Rotation} to convert the rotation matrix into Euler angles for each frame, and the translation vector can be directly extracted from the transformation matrix. To obtain the dense camera prompts for a camera trajectory, we break each trajectory into 4 chunks, convert each chunk into the intuitive 6-DoF values, and use a LLM to translate the 6-DoF values into a natural language description of the motion in that chunk. Fig.~\ref{fig:sup_trainingprompt_demo} shows two examples of annotated dense camera prompts.

Since the original authors did not provide captions for the videos in the dataset, we caption all the videos using a LLM and release our captions publicly.

\section{Details of Evaluation Metrics}
\label{sec:supp_metrics}
\begin{figure*}[t]
    \centering
    \includegraphics[width=0.7\linewidth]{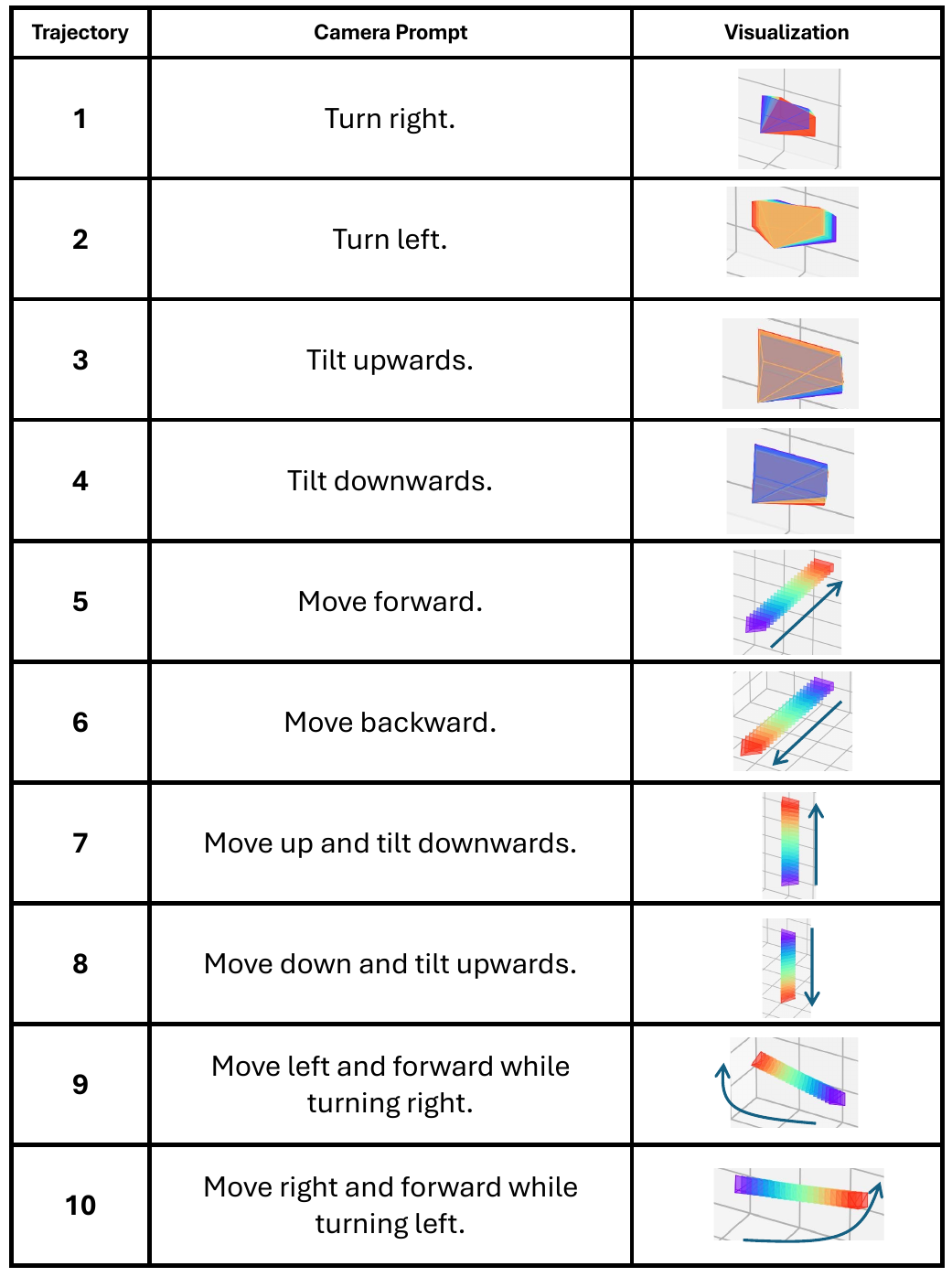}
    \caption{\textbf{10 simple trajectories used for quantitative evaluation.} For each test video, a target video with one of the 10 camera trajectories is generated by \ourmodel and other baseline models. The camera prompt of each trajectory shown here is used as input to \ourmodel, while other baseline models could take in either the camera prompt or the ground truth camera extrinsics parameters of the trajectory (Sec.~\ref{subsec:baseline_comparisons}). }
    \label{fig:sup_10_trajs}
\end{figure*}

In this section we discuss in more details about TransErr and RotErr, two metrics for evaluating the camera accuracy of the generated videos \citep{he2025cameractrl}. For each source video, we use \ourmodel and other baseline models to generate a video with a camera trajectory randomly sampled from one of 10 preset trajectories (Fig.~\ref{fig:sup_10_trajs}). Each preset trajectory has a sequence of ground truth camera rotation matrices $\mathbf{R}_{gt} \in \mathbb{R}^{f \times 3 \times 3}$ for $f$ frames and a sequence of ground truth translation vectors $\mathbf{T}_{gt} \in \mathbb{R}^{f \times 3}$. For each generated video, we use the structure-from-motion tool COLMAP \citep{schonberger2016structure} to extract a sequence of rotation matrices $\mathbf{R}_{gen} \in \mathbb{R}^{f \times 3 \times 3}$ and translation vectors $\mathbf{T}_{gen} \in \mathbb{R}^{f \times 3}$ estimated from the generated video. Then, RotErr is defined as

\begin{equation}
    \text{RotErr} = \sum_{i=1}^f \arccos \frac{tr(\mathbf{R}_{gen}^i \mathbf{R}_{gt}^{iT}) - 1}{2}
\end{equation}

where $\mathbf{R}_{gen}^i$, $\mathbf{R}_{gt}^{i}$ is the ground truth rotation matrix and the generated rotation matrix of the $i$-th frame. TransErr is defined as 

\begin{equation}
    \text{TransErr} = \sum_{i=1}^f \| \mathbf{T}_{gt}^i - \mathbf{T}_{gen}^i \|^2_2.
\end{equation}

In practice, we compute ground truth and generated camera poses as relative to the first frame and set the homogeneous extrinsics matrix of the first frame as the $4 \times 4$ identity matrix, and normalize $\mathbf{T}_{gt}$ and $\mathbf{T}_{gen}$ with a maximum norm of 1 for easy comparison across methods. 

We use COLMAP in the same way as \citet{xu2024camco}. For feature extractor, we set
\texttt{-SiftExtraction.estimate\_affine\_shape 1 -SiftExtraction.domain\_size\_pooling 1 -ImageReader.single\_camera 1}. For feature matching, we set
\texttt{-SiftMatching.guided\_matching 1 -SiftMatching.max\_num\_matches 65536}. In the case of COLMAP failure, we only compute TransErr and RotErr for the frames where COLMAP succeeds and are registered in common.

\section{\revise{Evaluation against Ground Truth Target Videos}}
\label{sec:supp_e5}
\revise{FVD in the main paper is computed between the source videos and the generated videos, which
is the usual convention for video-to-video generation but does not reveal whether the generated video
matches the particular new view and camera trajectory that was requested. The multi-camera dataset
\citep{bai2025recammaster} enables a direct test of this, as it records the same scene from ten
synchronized cameras, so that for any source camera the real video captured by the target camera is
also available. To evaluate our generated videos against the ground truth target videos, a total of $300$ such pairs are sampled, and each generated video is compared with its real target video (Tab.~\ref{tab:e5}). FVD between the generated videos and ground truth target videos measures both the visual quality and the camera trajectory fidelity of \ourmodel.

Four methods are evaluated on this set. Three receive only a text instruction. The first is \ourmodel. The second is the \textonlyzeroshot baseline, which takes the first frame of the source video together with the caption and the camera instruction joined into a single prompt and generates a video with the image-to-video mode of Wan2.1 \citep{wan2025wan}; because it never observes the remainder of the source video, it represents the weakest form of text-only camera
control. This baseline uses a $14$-billion-parameter image-to-video model, whereas \ourmodel and both
\recammaster variants use the $1.3$-billion-parameter text-to-video backbone. Given its substantially
larger capacity, a weak score for this baseline indicates the importance of text-based conditional training. The third method is \recammaster driven by an LLM rewriter that converts the sentence into a camera trajectory, the same
rewriter mechanism used for comparison on the main Shutterstock benchmark. The fourth is \recammaster
given the ground truth extrinsics; this method is an oracle, supplied with the exact target
trajectory rather than inferring it from text, and therefore constitutes an upper bound rather than a
fair baseline.

The three methods that condition on the full source video are nearly indistinguishable when measured against the source videos, scoring near $150$, but separate clearly when measured against the real target videos, at $116.8$ for \ourmodel, $121.1$ for \recammaster(Rewriter), and $92.0$ for \recammaster (Ground Truth). The
source-based comparison therefore reveals little about whether a method actually reaches the requested
viewpoint, and the comparison against the real target videos is the informative one. The text-only
zero-shot baseline is a distinct case, scoring $318.3$ against the real target videos and $311.5$
against the source videos, and is thus far from both, consistent with a setup in which only the first
frame is observed and the remaining motion must be synthesized from text.

The like-for-like comparison is \ourmodel against \recammaster (Rewriter), since both start
from a single sentence and use the $1.3$B backbone. \ourmodel attains the lower FVD against the
real target videos, $116.8$ against $121.1$, and against the source videos, $150.9$ against
$152.8$. 

FVD is reported rather than pixel-aligned measures such as PSNR or SSIM. Such measures are ill-suited
to this task, because the model is required to synthesize a view it has never observed, and a
plausible rendering that differs slightly in layout or texture from the recorded video is penalized
even when it is otherwise correct; they also reward conservative, blurred output. FVD compares
distributions of video features and is the more appropriate summary in this setting.

The oracle exceeds the text-driven methods on every measure, as expected given that it receives the
exact target trajectory. Although the $300$ source-target pairs were never used in
training, the scenes from which they are drawn were: the training set covers all $13{,}600$ scenes
($136{,}000$ videos, and $1{,}224{,}000$ possible ordered pairs, of which training sampled about
$20{,}000$). The model has therefore observed these scenes under other camera pairs, and the scores
reported here are likely optimistic relative to entirely novel scenes.}
\begin{table}[t]\centering\footnotesize
\setlength{\tabcolsep}{3pt}
\begin{tabular}{@{}lccc@{}}
\toprule
Method & $N$ & FVD vs.\ target $\downarrow$ & FVD vs.\ source $\downarrow$ \\
\midrule
\multicolumn{4}{@{}l}{\emph{Given only a text instruction}} \\
\ourmodel              & 300 & \textbf{116.8} & \textbf{150.9} \\
\recammaster (Rewriter)     & 300 & 121.1 & 152.8 \\
\textonlyzeroshot \cite{wan2025wan} & 300 & 318.3 & 311.5 \\
\midrule
\multicolumn{4}{@{}l}{\emph{Given the ground-truth camera trajectory}} \\
\recammaster (Ground Truth)                & 300 & 92.0 & 150.6 \\
\bottomrule
\end{tabular}
\caption{\revise{\textbf{Evaluation against the true target view.} The
multi-camera dataset of \citet{bai2025recammaster} records each scene from ten synchronized cameras, so a real video exists for the view each method is asked to produce, and all methods are scored on the same $300$ pairs. \ourmodel achieves improved FVD against both source videos and ground truth target videos than \recammaster (Rewriter) and the text-only zero-shot baseline. \recammaster (Ground Truth) receives the exact target camera trajectory instead of inferring it from text, and it
remains clearly ahead. FVD at $N{=}300$ is not comparable to the $N{=}1000$ FVD in Tab.~\ref{table:baseline}. We chose camera pairs that were unseen in training.}}
\label{tab:e5}
\end{table}

\section{\revise{Source Scene Preservation Metrics}}
\label{sec:supp_preservation}

\revise{
We evaluate source scene preservation using four complementary measures, computed on the same
$N{=}1000$ Shutterstock test videos for every method. The first is CLIP-V, defined as in the main
paper using CLIP image representations~\cite{radford2021learning}. The second is DINO-V, an analogous
frame-level visual similarity measure computed from the CLS features of the pretrained
\texttt{dinov2-base} model~\cite{oquab2023dinov2}. Compared with CLIP, whose representations are
learned through image-text contrastive supervision, DINOv2 provides self-supervised visual features
and therefore offers a complementary measure of visual content preservation.

The third metric, DINO-Cons., measures temporal consistency within each generated video as the mean cosine similarity between DINOv2 features of consecutive frames. This is inspired by the subject consistency evaluation in VBench~\cite{huang2024vbench}, which likewise uses similarities between DINO features across video frames to quantify temporal consistency of visual content. We use only consecutive frame similarities here, making DINO-Cons. primarily a measure of local temporal smoothness rather than fidelity to the source video.

Finally, we introduce FlowCorr to directly measure preservation of source dynamics. We estimate dense optical flow between consecutive sampled frames using RAFT~\cite{teed2020raft}, spatially average the flow magnitude for each frame pair to obtain a temporal motion magnitude profile, and compute the Pearson correlation between the profiles of the source and generated videos. Unlike appearance-based similarity measures, FlowCorr therefore evaluates whether the generated video reproduces the temporal pattern of motion in the source, while being insensitive to the absolute scale of the motion magnitude.

All four metrics are computed using $K{=}25$ frames sampled at matched normalized timestamps. For the four methods that generate $81$ frames, these correspond to the same frame indices in the source and generated videos; for GCD and DaS, whose output lengths differ, frames are matched by normalized time.

Tab.~\ref{tab:preservation} highlights the importance of using more discriminative source scene preservation metrics. Among the four strongest methods, CLIP-V spans only $1.6$ points, whereas the range of DINO-V is $3.4\times$ larger and yields statistically meaningful differences, suggesting that CLIP-V alone is too coarse to reliably distinguish their preservation quality. FlowCorr provides an orthogonal view: it clearly separates \ourmodel (approximately $0.34$) from \textonlyzeroshot generation ($0.13$), and both from GCD and DaS (approximately $0.01$). \ourmodel and \recammaster (Ground Truth) are statistically tied at the top, with their relative ordering reversing between CLIP-V and DINO-V. Finally, DINO-Cons. ranks \textonlyzeroshot generation near the top despite its substantially lower FlowCorr, confirming that DINO-Cons. primarily captures temporal smoothness or short-term appearance consistency rather than preservation of the source dynamics.
}
\providecommand{\std}[1]{{\scriptsize$\pm$#1}}
\begin{table*}[t]\centering\small
\caption{\revise{\textbf{Source scene preservation on the Shutterstock test set ($N{=}1000$
videos).} Entries are mean$\pm$std over $1000$ videos, with the best in bold.
CLIP-V is saturated, spanning only $1.6$ points across the four strong methods, whereas DINO-V spans
$3.4$ times as wide and shows statistically meaningful gaps. \ourmodel and \recammaster (Ground Truth) are
statistically tied at the top over all four metrics, demonstrating the \ourmodel is better than or comparable to ground truth camera parameter conditioning.}}
\label{tab:preservation}
\begin{tabular}{lcccc}
\toprule
Method & CLIP-V $\uparrow$ & DINO-V $\uparrow$ & DINO-Cons.\ $\uparrow$ & FlowCorr $\uparrow$ \\
\midrule
\ourmodel & \textbf{91.2\std{3.5}} & 84.1\std{9.8} & \textbf{94.6\std{3.6}} & 0.34\std{0.40} \\
\recammaster (Ground Truth) & 91.1\std{3.3} & \textbf{84.3\std{9.0}} & 94.4\std{3.6} & \textbf{0.36\std{0.38}} \\
\recammaster (Rewriter) & 89.8\std{4.7} & 81.0\std{12.6} & 93.8\std{3.8} & 0.35\std{0.40} \\
\midrule
\textonlyzeroshot & 89.6\std{4.1} & 78.9\std{12.8} & 94.4\std{3.9} & 0.13\std{0.34} \\
\gcdolly & 81.4\std{6.4} & 60.5\std{15.4} & 87.9\std{6.4} & 0.01\std{0.46} \\
\das & 86.5\std{5.4} & 71.2\std{14.7} & 93.7\std{3.7} & 0.01\std{0.34} \\
\bottomrule
\end{tabular}
\end{table*}

\begin{figure*}[t]
    \centering
    \includegraphics[width=\textwidth]{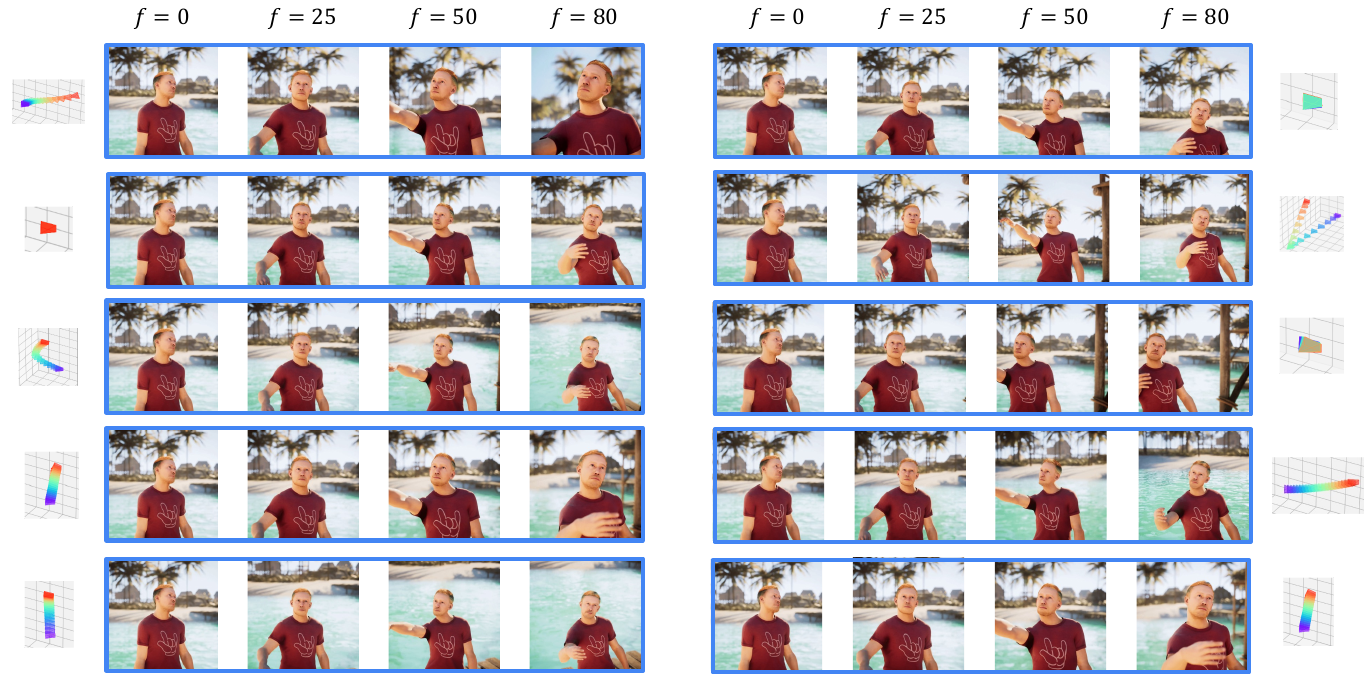}
    \caption{\textbf{An example dynamic scene from the synthetic training dataset provided by \citet{bai2025recammaster}} 10 videos with different random camera trajectories are rendered in each dynamic scene. The aspect ratio of videos are not preserved for visualization purpose.}
    \label{fig:sup_dataset_demo}
\end{figure*}

\section{Design Choices of the Text-Camera Alignment Module} \label{sec:supp_ablation_alignment_module}
We explore various designs of the \revise{text--camera} alignment module in Sec.~\ref{subsec:text_camera_alignment}. To recap, our current design is as follows. Let $\textbf{T}^c_{dense} = \{\textbf{T}^c_1, \ldots, \textbf{T}^c_S\}$ denote the $S$ dense camera prompts, and let $\mathcal{E} \in \mathbb{R}^{f \times 6}$ be the 6-DoF camera extrinsics trajectory for a target video of $f$ frames. We train a regression model $\mathbf{g}$ to predict the extrinsics of each video segment from the corresponding camera prompt embedding. For the $i$-th chunk, we use the mean-pooled T5 embedding of $\mathbf{T}^c_i$ and predict a sequence of $\frac{f}{S}$ camera poses:
\begin{equation}
    \textbf{g}\Big(\text{T5}\big(\textbf{T}^c_i\big)\Big) \in \mathbb{R}^{\frac{f}{S} \times 6}
\end{equation}
The alignment loss is then defined as
\begin{equation}
    \mathcal{L}_{align} = \frac{1}{S} \sum_{i=1}^S \Big\Vert \textbf{g}\Big(\text{T5}\big(\textbf{T}^c_i\big)\Big) - \mathcal{E}\Big[\big(i-1\big)\frac{f}{S}:i\frac{f}{S}\Big] \Big\Vert^2_2.
\end{equation}

The $\textbf{g}$ above predicts the absolute 6-DoF camera extrinsics of each chunk spanning $\frac{f}{S}$ frames. An alternative design would be to have $\textbf{g}$ predict the camera extrinsics of each chunk, relative to the first frame of each chunk. Specifically, with 
$\mathcal{E} \in \mathbb{R}^{f \times 6}$ be the 6-DoF camera extrinsics trajectory for the entire target video of $f$ frames, we define an alternative $\mathcal{E}^{rel} \in \mathbb{R}^{S \times \frac{f}{S} \times 6}$. Each $\mathcal{E}^{rel}_i \in \mathbb{R}^{\frac{f}{S} \times 6}$ for the $i$-th chunk contains the 6-DoF camera extrinsics trajectory for the $\frac{f}{S}$ frames in that chunk. However, we let $\mathcal{E}^{rel}_i[0] = (0, 0, 0, 0, 0, 0)$, and recompute the relative positions of the camera poses in the following frames with respect to $\mathcal{E}^{rel}_i[0]$. That is, we define the camera pose of the first frame of each chunk to be at the origin, then calculates the transformations with respect to the origin for the following frames. The alignment loss then becomes
\begin{equation}
    \mathcal{L}_{align} = \frac{1}{S} \sum_{i=1}^S \Big\Vert \textbf{g}\Big(\text{T5}\big(\textbf{T}^c_i\big)\Big) - \mathcal{E}^{rel}_i \Big\Vert^2_2.
\end{equation}

The third design choice replaces regression with classification. Recall that the 6 degrees of freedom are roll, pitch, yaw, x, y, z. For the x, y, z coordinates, we normalize their values between 0 and 1, so it is reasonable to predict their values through regression. However, the three Euler angles are discrete values between $-180\degree$ and $180\degree$, hence it makes more sense to treat the prediction problem for Euler angles as classification problems. Let $\mathcal{E}^{rel}_i = [\theta_i \in \mathbb{R}^3, t_i \in \mathbb{R}^3]$. For each angular dimension $d \in \{1,2,3\}$, define $K$ bins with centers $\{c_{d,k}\}_{k=1}^K$ and a hard binning map
\begin{equation}
    y_{i,d} = \arg \min_{k\in\{1,\ldots, K\}}| \theta_{i,d} - c_{d,k}|.
\end{equation}

The model $\mathbf{g}$ produces classification logits $\mathbf{a}_{i,d} \in \mathbb{R}^K$ with $\mathbf{q}_{i,d} = \text{softmax}(\mathbf{a}_{i,d})$ as well as a regression prediction $\hat{t}_i \in \mathbb{R}^3$. The alignment loss for this design is
\begin{equation}
\mathcal{L}
= \frac{1}{S}\sum_{i=1}^{S}\Bigg[
\underbrace{\frac{1}{3}\sum_{d=1}^{3}\Big(-\log q_{i,d,y_{i,d}}\Big)}_{\text{CE on first 3 dims}}
\;+\;
\underbrace{\lambda\,\big\|\hat{\mathbf{t}}_i-\mathbf{t}_i\big\|_2^2}_{\text{MSE on last 3 dims}}
\Bigg].
\end{equation}

\section{Limitations}\label{sec: limitations}
While \ourmodel can produce high-quality videos with flexible camera trajectories from simple text instructions, it still has certain limitations. The first stems from biases in the training data (Appendix Fig.~\ref{fig:sup_dataset_demo}). Aside from turning left/right or tilting up/down, most training videos involve tracking shots where the camera follows the primary subject. As a result, the model tends to center and follow the subject, making it difficult to move the camera away. The second limitation concerns precision of control. During training data labeling (Sec.~\ref{subsec:training_data}), we do not embed exact numerical values in the camera prompts. Consequently, instructions such as \textit{“Turn right 20 degrees.”} and \textit{“Turn right 30 degrees.”} both result in a rightward turn in the generated video, but the degree of rotation is not strictly enforced.

 \begin{figure*}[t]
    \centering
    \includegraphics[width=\textwidth]{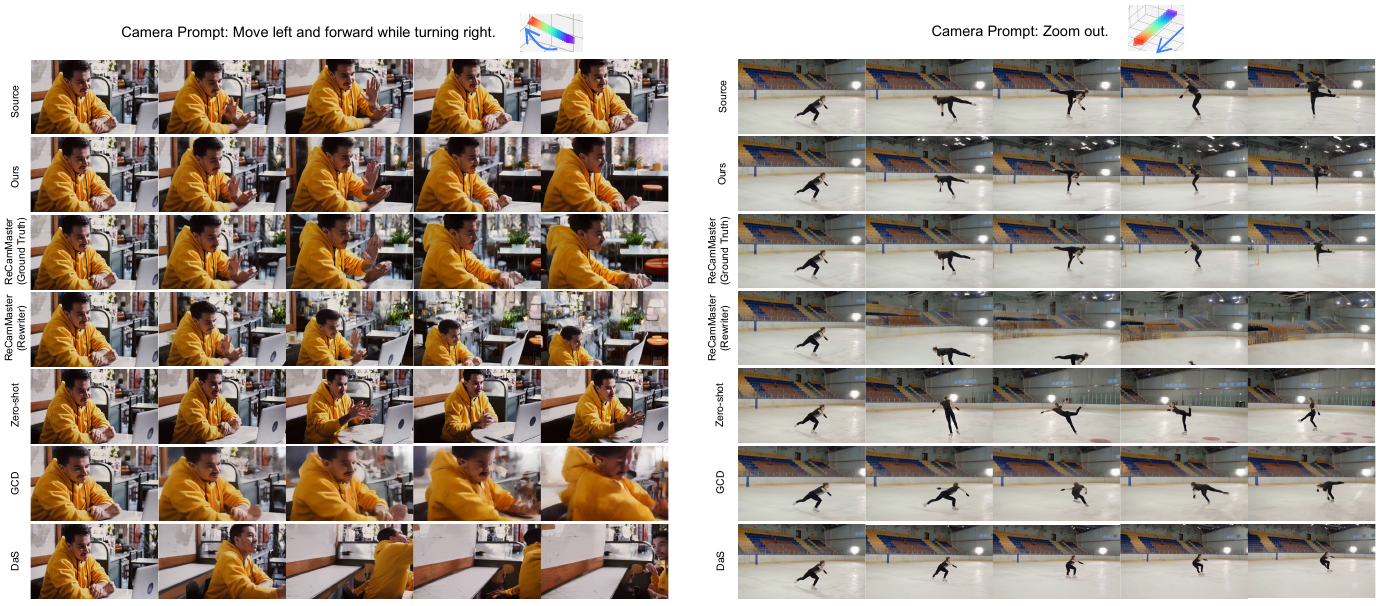}
    \caption{\textbf{Visualizations of camera-controlled video-to-video generation of each method.} Source video is shown on the first row. \ourmodel generates target video conditioned on a simple camera prompt, while other baselines are conditioned on various forms of the desired camera motion discussed in Sec.~\ref{subsec:baseline_comparisons}. Video captions are omitted for simplicity.}
    \label{fig:baseline_comparisons}
    
\end{figure*}
\begin{figure*}[t]
    \centering
    \includegraphics[width=0.7\linewidth]{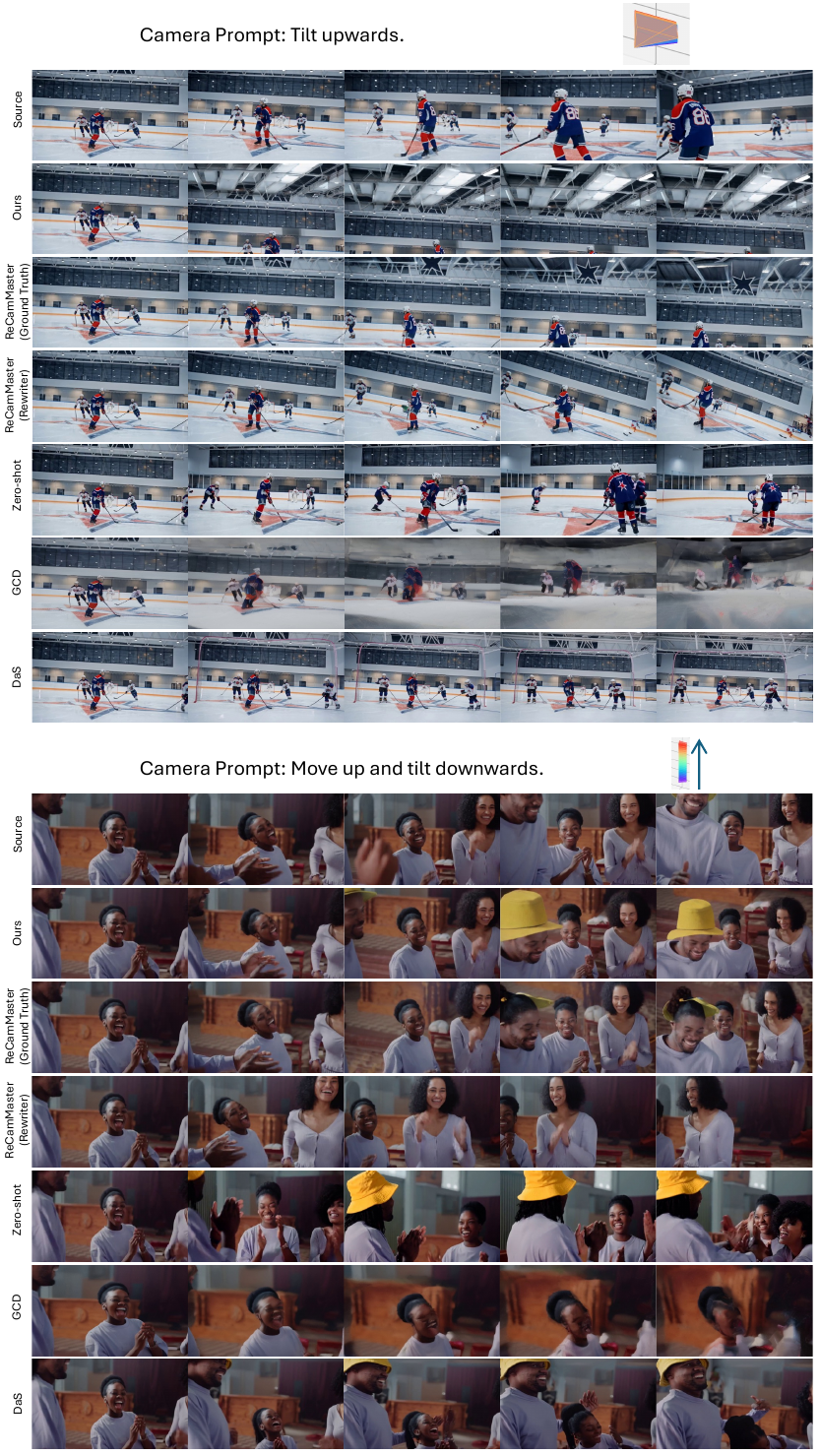}
    \caption{\textbf{More visualizations of \ourmodel compared with other methods.} Video captions are omitted for simplicity.}
    \label{fig:sup_more_comparisons}
\end{figure*}

\begin{figure*}[t]
    \centering
    \includegraphics[width=0.8\linewidth]{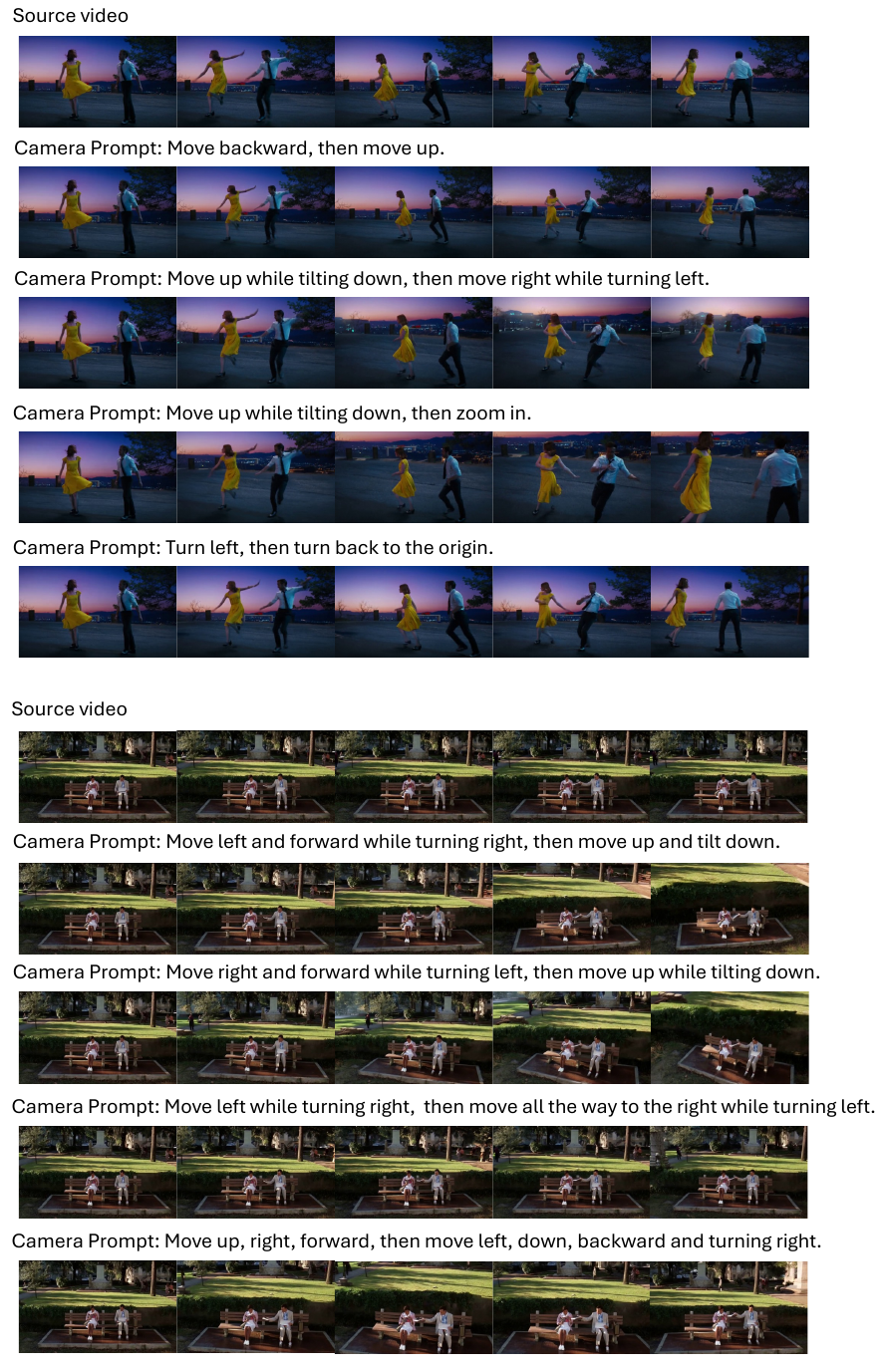}
    \caption{\textbf{More examples of arbitrary camera control from natural language instructions.} Video captions are omitted for simplicity.}
    \label{fig:sup_more_arbitrary_controls}
\end{figure*}

\begin{figure*}[t]
    \centering
    \includegraphics[width=0.9\linewidth]{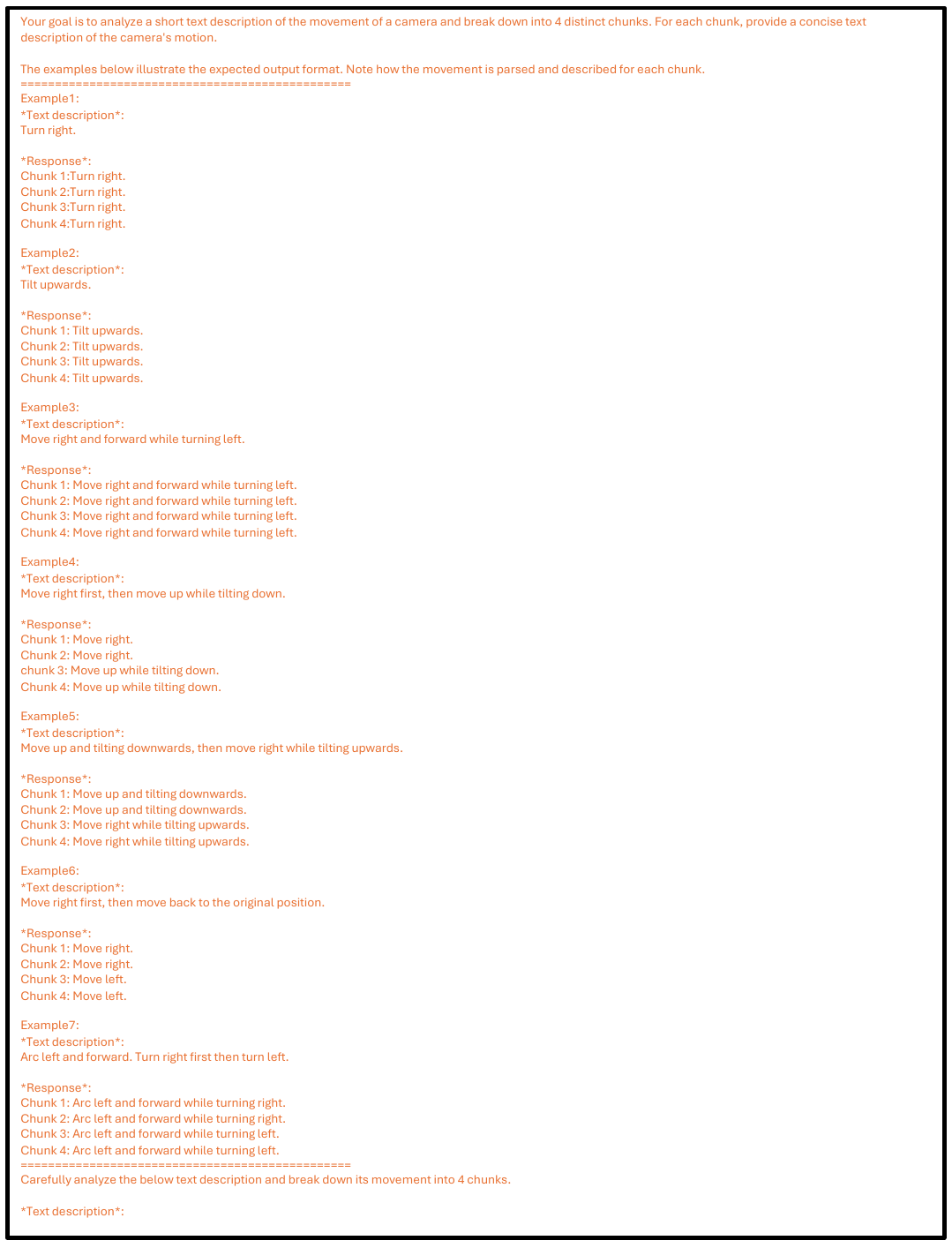}
    \caption{\textbf{Prompt for the LLM rewriter that translates the user-provided camera prompt into 4 dense prompts.}}
    \label{fig:sup_rewriter_prompt_text}
\end{figure*}

\begin{figure*}[t]
    \centering
    \includegraphics[width=0.9\linewidth]{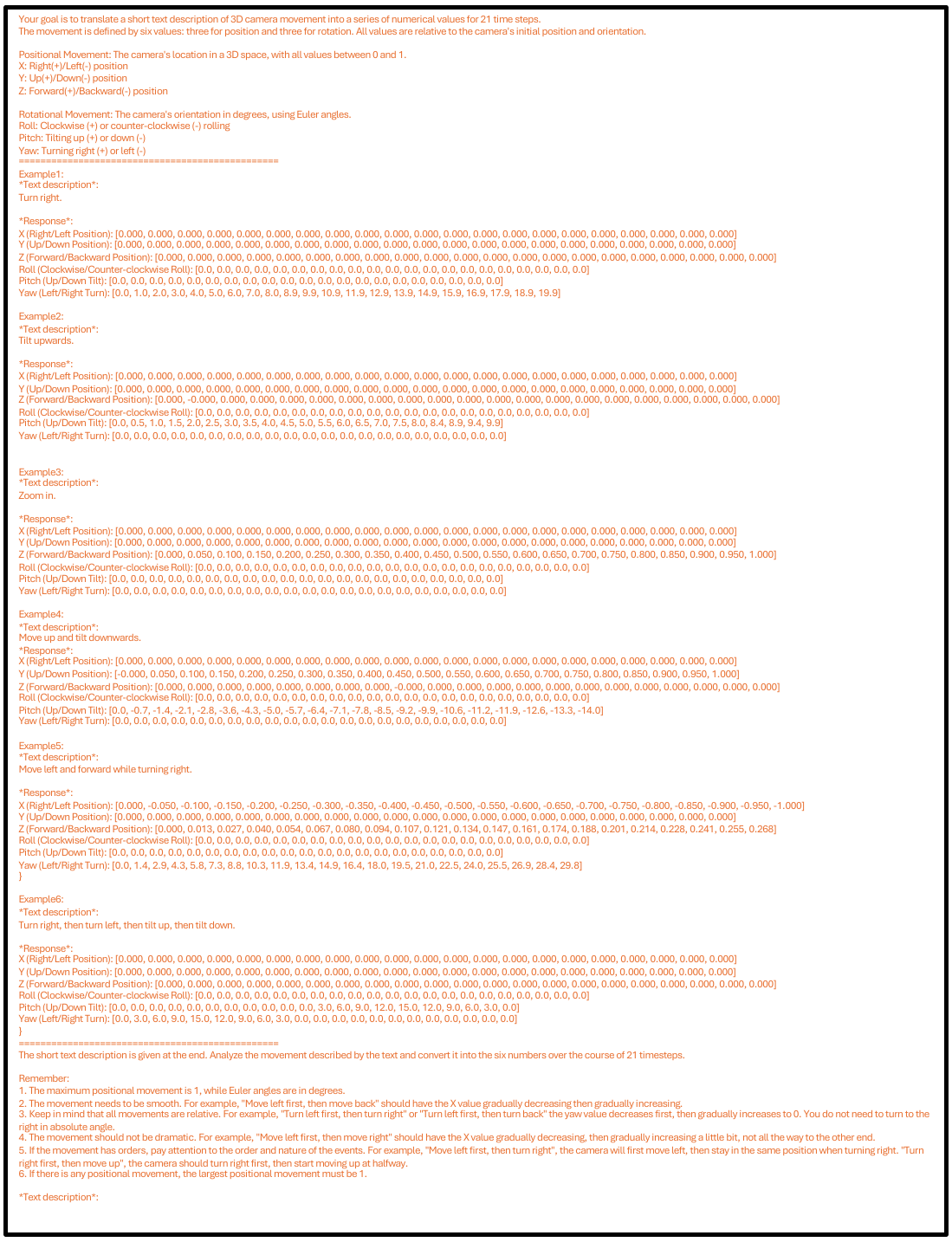}
    \caption{\textbf{Prompt for the LLM rewriter that translates the user-provided camera prompt into 6-DoF camera extrinsics parameters.}}
    \label{fig:sup_rewriter_prompt_camera}
\end{figure*}

\end{document}